\documentclass[letterpaper]{article} 
\usepackage[preprint]{aaai2027}  
\makeatletter\let\arxivSavedMaketitle\maketitle\let\arxivSavedAtMaketitle\@maketitle\makeatother
\AtBeginDocument{\thispagestyle{plain}}  
\usepackage[hyphens]{url}  
\usepackage{graphicx} 
\usepackage{natbib}  
\usepackage{caption} 
\usepackage{algorithm}
\usepackage{algorithmic}
\usepackage{amsmath,amssymb}

\usepackage{newfloat}
\usepackage{listings}
\DeclareCaptionStyle{ruled}{labelfont=normalfont,labelsep=colon,strut=off} 
\floatstyle{ruled}
\newfloat{listing}{tb}{lst}{}
\floatname{listing}{Listing}

\usepackage{booktabs}

\usepackage{placeins}

\title{vMF-CLIP: Learning Hyperspherical Concentrations through Feature Norms}
\author{
    Shota Sato,
    Hajime Kiyama,
    Tosho Hirasawa,
    Mamoru Komachi
}
\affiliations{
    Hitotsubashi University\\
    \{shota, hajime, tosho, komachi\}@scl.sds.hit-u.ac.jp
}

\begin{document}

\maketitle

\begin{abstract}
Contrastive Language–Image Pre-training (CLIP) compares L2-normalized features, discarding their pre-normalized norms from cross-modal matching.
These discarded norms, however, may still be informative; we observe that retrieval failures anchored by low-norm images tend to drift toward weakly related captions, whereas those anchored by high-norm images still describe similar scenes.
As a modeling choice, we read this norm as a concentration and propose vMF-CLIP, which represents each embedding as a von Mises–Fisher distribution: its mean direction preserves the semantic content, and its norm is learned into a concentration channel that sets the distribution's sharpness.
The two distributions of an image–text pair are then compared through a probability product kernel, which incorporates both direction and concentration into contrastive learning.
Our closed-form analysis suggests a chain from the reused norms to retrieval behavior: the norms determine a pair-specific local score sensitivity that acts as an effective inverse temperature; a higher query-side sensitivity sharpens the retrieval distribution; and a sharper distribution is expected to retrieve more reliably.
Experiments first show that, under its probability product kernel score, vMF-CLIP improves retrieval over standard CLIP.
We then find that the behavior of trained models is consistent with each link of the theoretical chain.
Finally, we show that the learned concentrations provide a low-cost signal for ranking retrieved pairs by reliability.
\end{abstract}
\begin{links}
    \link{Code}{https://github.com/ShotaSato01/vmf-clip}
\end{links}


\section{Introduction}

\begin{figure}
\centering
\includegraphics[keepaspectratio, scale=0.20]
{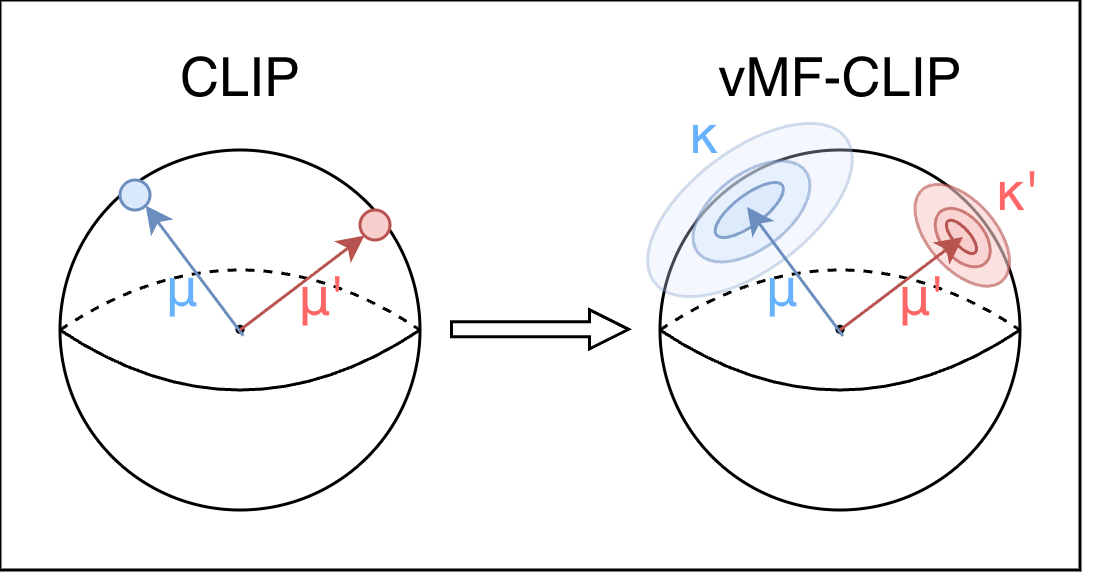}
\caption{
CLIP represents each embedding as a point on the unit hypersphere; vMF-CLIP extends it to a vMF distribution whose mean direction $\mu$ preserves the semantics and whose concentration $\kappa$ derives from the pre-normalized norm.
}
\label{fig:vMF-CLIP}
\end{figure}

\begin{figure*}
\centering
\includegraphics[keepaspectratio, scale=0.24]
{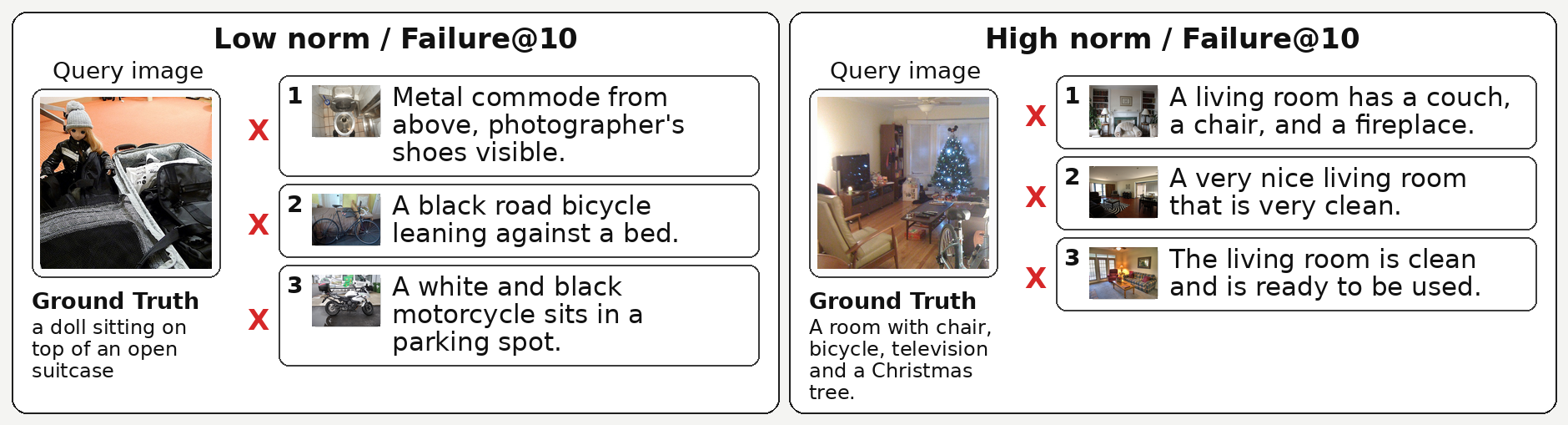}
\caption{
Failure examples in image-to-text retrieval on COCO with our CC3M-trained OpenCLIP baseline (ground truth not in top 10).
Captions retrieved for low-norm images drift semantically; those for high-norm images still describe similar scenes.
}
\label{fig:failure}
\end{figure*}

Contrastive Language--Image Pre-training (CLIP)~\cite{CLIP} has become a foundational vision-language model, widely used for zero-shot recognition, cross-modal retrieval~\cite{Zhou2024,NeighborRetr}, and as a visual encoder in multimodal models~\cite{BLIP-2,LLaVa,LLaVa-1.5,MLLM_survey_2024}.

CLIP represents images and texts as L2-normalized features and compares them using cosine similarity.
This design preserves feature direction while removing pre-normalized feature magnitude from image--text matching.
Feature magnitude therefore does not enter the similarity score and is often treated as an incidental by-product of the encoder.
We ask whether this magnitude can instead be assigned a principled geometric role in representation and learning.

Our motivation comes from a simple observation.
As shown in Figure~\ref{fig:failure}, retrieval failure pairs anchored by low-norm images tend to contain captions that drift toward weakly related concepts, whereas those anchored by high-norm images tend to contain captions describing similar visual events or scenes; Appendix~\ref{app:secA} quantifies the frequency and severity of these retrieval failures over all 5{,}000 queries.
This image-side pattern suggests that the discarded norm may carry reliability information; rather than establishing the norm as a generic confidence estimator, it motivates reconsidering what magnitude could represent in a hyperspherical model.
We assign concentrations to both modalities, since a caption can also commit more or less firmly to its content.

We therefore propose vMF-CLIP, which represents each image and text embedding as a von Mises--Fisher distribution~\cite{mardia1999directional,banerjee2005clustering} on the unit hypersphere.
As illustrated in Figure~\ref{fig:vMF-CLIP}, the normalized feature is treated as the mean direction $\mu$ and preserves CLIP's semantic representation, while the pre-normalized feature norm is mapped to the concentration $\kappa$, which represents the sharpness of the distribution around that direction on the hypersphere.
The image-side and text-side distributions are compared using a probability product kernel (PPK)~\cite{Jebara2004PPK} score.
Unlike cosine similarity, this score depends on both directional alignment and norm-derived concentration, thereby incorporating previously unused feature-norm information into image--text matching.

This formulation provides a mechanism through which norm-based reliability can arise.
We derive that the image-side and text-side concentrations jointly set each pair's local score sensitivity---an effective inverse temperature---at its feature angle.
We further show that, when all candidates share one concentration, a higher query-side sensitivity monotonically sharpens the query-conditioned retrieval distribution, which is in turn expected to retrieve more reliably.


We evaluate this interpretation from its underlying mechanism to its practical consequences.
Experiments show that vMF-CLIP preserves retrieval performance while learning concentrations that realize the derived temperature roles.
The learned concentrations further serve as a low-cost signal for assessing the reliability of retrieved pairs.

Our contributions are as follows:
\begin{itemize}
\item We give the feature norms discarded by CLIP normalization an explicit hyperspherical interpretation as vMF concentrations and incorporate them into image--text matching through a probability product kernel.

\item We show in closed form that the two concentrations jointly set each pair's local score sensitivity, which acts as an effective inverse temperature, and demonstrate that, when all candidates share one concentration, increasing the query concentration monotonically sharpens the retrieval distribution.

\item We empirically show that vMF-CLIP improves PPK retrieval over standard CLIP, that trained models behave consistently with the derived chain, and that the learned concentrations provide a low-cost signal for ranking retrieved pairs by reliability.
\end{itemize}

\section{Related Work}

\paragraph{Feature Norms and Pre-normalized Geometry}
Although L2-normalized embeddings are widely used in retrieval and contrastive learning, the feature magnitude removed from similarity computation can retain useful information.
Vector norms have been linked to word importance~\cite{yokoi-etal-2020-word}, while feature magnitude and hyperspherical concentration have been studied as indicators of certainty or confidence in metric learning and recognition~\cite{A-Non-isotropic,li2021spherical}.
CLIP feature magnitude has also been used as an auxiliary cue for image quality assessment~\cite{liao2026beyond}, and the geometry of pre-normalized CLIP features has been related to instance-level uncertainty and conformity~\cite{pmlr-v267-levi25b}.

Most directly related, \citet{A-Non-isotropic} interpret image embedding norms as von Mises--Fisher concentrations in proxy-based deep metric learning and relate concentration to temperature scaling and uncertainty-aware gradients.
Their setting is unimodal, comparing image instances with learned class proxies; vMF-CLIP instead considers bidirectional instance-level image--text matching, where both modalities' concentrations jointly set each pair's score sensitivity.

\paragraph{Probabilistic and Hyperspherical Vision--Language Embeddings}
Probabilistic embeddings represent images and texts as distributions to model ambiguity, one-to-many correspondences, and retrieval uncertainty~\cite{chun2021probabilistic,li2022differentiable,pishdad2022uncertainty}.
This perspective has also been applied to compositional retrieval~\cite{Neculai_2022_CVPR}, language--image pre-training~\cite{chun2025prolip}, and post-hoc probabilistic adaptation of pretrained or frozen vision--language models~\cite{Upadhyay_2023_ICCV,NEURIPS2025_af835bd1}, and prototype-based uncertainty has been proposed for cross-modal retrieval~\cite{li2023pau}.
Separately, training-free methods estimate uncertainty from frozen CLIP models using score distributions, stochastic consistency, or adversarial stability~\cite{gomez2025overtop1}.
More broadly, probabilistic and hyperspherical representations have been studied through hedged embeddings, vMF latent spaces, and spherical representation learning~\cite{oh2018modeling,davidson2018hyperspherical,scott2021vmf}, as well as vMF-based prompt learning~\cite{Shao_Guo_Li_Miao_Duan_Long_2026}.
The vMF concentration has also been predicted as an uncertainty measure for corruption detection and multimodal fusion~\cite{li2024probabilisticcontrastivelearningexplicit,ijcai2025p600}.

Unlike approaches that parameterize separate probabilistic representations or introduce dedicated uncertainty-prediction modules, vMF-CLIP adds no parameters: it derives concentration from the pre-normalized feature norms already produced by the image and text encoders.
It represents both modalities as vMF distributions and compares them directly using a probability product kernel within a bidirectional contrastive objective.



\section{vMF-CLIP: Reusing Norms as Concentrations}
vMF-CLIP gives both components of a pre-normalized feature an explicit role: its normalized direction becomes the mean direction $\mu$ and retains CLIP's semantic representation, while its magnitude is mapped to the concentration $\kappa$ of a hyperspherical distribution.
We first identify where standard CLIP removes magnitude, define the norm-to-$\kappa$ mapping, and incorporate the concentrations into contrastive matching through a probability product kernel.

\subsection{CLIP Separates Direction from Magnitude}

We first revisit conventional CLIP~\cite{CLIP} from the viewpoint of hyperspherical representation learning.
Given an image $x_i$ and a text $t_j$, CLIP encodes them as pre-normalized features
\begin{equation*}
z_i^{\mathrm{img}} = f_{\mathrm{img}}(x_i),
\qquad
z_j^{\mathrm{txt}} = f_{\mathrm{txt}}(t_j).
\end{equation*}
These features are L2-normalized onto the unit hypersphere:
\begin{equation*}
\mu_i^{\mathrm{img}}
=
\frac{z_i^{\mathrm{img}}}{\|z_i^{\mathrm{img}}\|_2},
\qquad
\mu_j^{\mathrm{txt}}
=
\frac{z_j^{\mathrm{txt}}}{\|z_j^{\mathrm{txt}}\|_2}.
\end{equation*}
The standard CLIP score is
\begin{equation*}
s_{ij}^{\mu}
=
\gamma
(\mu_i^{\mathrm{img}})^{\top}
\mu_j^{\mathrm{txt}},
\end{equation*}
where $\gamma$ is a learnable logit scale.

For a mini-batch of $B$ matched image--text pairs, CLIP optimizes the bidirectional contrastive objective $\mathcal{L}_{\mu}=(\mathcal{L}_{\mathrm{I2T}}+\mathcal{L}_{\mathrm{T2I}})/2$, where
\begin{equation*}
\mathcal{L}_{\mathrm{I2T}}
=
-\frac{1}{B}
\sum_{i=1}^{B}
\log
\frac{
\exp(s_{ii}^{\mu})
}{
\sum_{j=1}^{B}
\exp(s_{ij}^{\mu})
},
\end{equation*}
and $\mathcal{L}_{\mathrm{T2I}}$ is defined symmetrically.

Thus, the CLIP objective depends only on normalized directions, and the pre-normalized feature norm does not enter the similarity score.
vMF-CLIP keeps the normalized direction as semantic content and reintroduces the discarded norm as a concentration signal.

\subsection{Reinterpreting Magnitude as vMF Concentration}

Since CLIP features lie on the unit hypersphere, the von Mises--Fisher (vMF) distribution~\cite{mardia1999directional,banerjee2005clustering} provides a natural distributional extension.
We represent each image and text embedding as
\begin{equation*}
e_i^{\mathrm{img}}
\sim
\mathrm{vMF}
\left(
\mu_i^{\mathrm{img}},
\kappa_i^{\mathrm{img}}
\right),
\qquad
e_j^{\mathrm{txt}}
\sim
\mathrm{vMF}
\left(
\mu_j^{\mathrm{txt}},
\kappa_j^{\mathrm{txt}}
\right).
\end{equation*}
This distributional view is purely analytic: no sampling is performed, and the distributions enter the model only through the closed-form kernel introduced below.

The vMF density is
\begin{equation*}
p(e;\mu,\kappa)
=
C_d(\kappa)
\exp
\left(
\kappa\mu^{\top}e
\right),
\end{equation*}
where $\|e\|_2=\|\mu\|_2=1$, $\mu$ is the mean direction, $\kappa\geq0$ is the concentration parameter, $d$ is the embedding dimension, and $C_d(\kappa)$ is the normalization constant.
A larger $\kappa$ produces a distribution more sharply concentrated around $\mu$.
In vMF-CLIP, $\mu$ preserves the semantic direction used by CLIP, while the pre-normalized feature norm determines $\kappa$.

Let
\begin{equation*}
n=\|z\|_2
\end{equation*}
denote the pre-normalized feature norm.
Motivated by prior observations that larger feature norms can be associated with greater importance or confidence~\cite{yokoi-etal-2020-word,A-Non-isotropic}, we posit that larger pre-normalized norms correspond to greater directional concentration and use $n$ as a concentration signal.
The mapping from $n$ to $\kappa$ should therefore preserve the ordering of norms, while remaining insensitive to modality-specific differences in overall norm scale, which should not themselves be read as concentration.

Because $n$ is nonnegative, unbounded, and encoder- and modality-dependent while $\kappa$ is intrinsic to vMF geometry, we connect them through a bounded intermediate variable $c \in [0,1)$.
Let $\bar n$ denote the modality-average norm and
\begin{equation*}
r
=
\frac{n}{\bar n}
\end{equation*}
the \emph{relative} norm of a feature within its modality.
We map $r$ to
\begin{equation*}
c
=
\frac{c_0\, r}{c_0\, r + (1 - c_0)},
\end{equation*}
where $c_0 \in (0,1)$ is the single hyperparameter of the mapping.
It fixes the operating point: a feature with the modality-average norm ($r = 1$) is assigned the reference value $c = c_0$.
As required, the mapping is strictly increasing in $n$ and, depending only on the ratio $n/\bar n$, invariant to any common rescaling of norms within a modality.




Finally, we use the standard inverse approximation from mean resultant length to vMF concentration~\cite{banerjee2005clustering} as the link function that maps $c$ to $\kappa$:
\begin{equation}
\kappa
\approx
\frac{c(d-c^2)}{1-c^2}.
\label{eq:kappa_mapping}
\end{equation}
Eq.~\eqref{eq:kappa_mapping} canonically maps an observed mean resultant length to a vMF concentration~\cite{banerjee2005clustering}; we apply it by treating the calibrated relative norm as an empirical resultant length, an assumption shown in Appendix~\ref{app:secB} to be numerically consistent with our other approximations.
The resulting mapping is monotonic: higher norms yield more concentrated distributions.

During training, $\bar n$ is tracked separately for each modality by an exponential moving average of the batch-mean norm.
At evaluation, $\bar n$ is frozen per modality at a reference mean estimated from held-out CC3M pairs, so every inference-time quantity is fixed before any test data are seen and a single retrieved pair suffices to compute its concentrations.
Gradients flow through each sample's own norm into $c$ and $\kappa$, while $\bar n$ is treated as a constant.
The encoders therefore shape both direction and concentration during training.
The theoretical results below hold for any fixed $\bar n$; how it is estimated is a calibration policy, not an assumption required by the theory.
\subsection{Reintroducing Concentration into Matching}
Since each embedding is now a distribution rather than a point, the comparison must be redefined between distributions.
We measure the overlap between the two hyperspherical distributions using the probability product kernel (PPK), with exponent $\lambda=1$ (the expected-likelihood kernel):
\begin{equation*}
K(p_i^{\mathrm{img}}, p_j^{\mathrm{txt}})
=
\int_{\mathbb{S}^{d-1}} p_i^{\mathrm{img}}(e)\, p_j^{\mathrm{txt}}(e)\, \mathrm{d}e.
\end{equation*}
For two vMF distributions, this kernel admits the closed form
\begin{equation*}
K(p_i^{\mathrm{img}}, p_j^{\mathrm{txt}})
=
\frac{C_d(\kappa_i^{\mathrm{img}})\, C_d(\kappa_j^{\mathrm{txt}})}{C_d(\rho_{ij})},
\end{equation*}
where
\begin{equation*}
\rho_{ij}
=
\bigl\|
\kappa_i^{\mathrm{img}} \mu_i^{\mathrm{img}}
+
\kappa_j^{\mathrm{txt}} \mu_j^{\mathrm{txt}}
\bigr\|_2 ,
\end{equation*}
which expands to
\begin{equation}
\rho_{ij}
=
\sqrt{
\left(
\kappa_i^{\mathrm{img}}
\right)^2
+
\left(
\kappa_j^{\mathrm{txt}}
\right)^2
+
2
\kappa_i^{\mathrm{img}}
\kappa_j^{\mathrm{txt}}
\cos\theta_{ij}
},
\label{eq:rho}
\end{equation}
with
\begin{equation*}
\cos\theta_{ij}
=
\left(
\mu_i^{\mathrm{img}}
\right)^{\top}
\mu_j^{\mathrm{txt}}.
\end{equation*}
The kernel thus depends on both directional alignment and the two concentrations: the PPK brings the norm-derived information back into the comparison, in contrast to the CLIP score that depends only on direction.

Its logarithm defines the exact matching score
\begin{equation}
s_{ij}^{\mathrm{exact}}
=
\log C_d
\left(
\kappa_i^{\mathrm{img}}
\right)
+
\log C_d
\left(
\kappa_j^{\mathrm{txt}}
\right)
-
\log C_d
\left(
\rho_{ij}
\right),
\label{eq:exact_ppk_score}
\end{equation}
which reintroduces the pre-normalized norms through the two concentrations.
Here, $C_d$ is the exact vMF normalizer involving a modified Bessel function, and this exact form establishes the probabilistic origin of the score.

Because high-order Bessel functions are numerically delicate and costly in high dimensions, our implementation uses the following closed-form approximation to the log normalizer:
\begin{equation}
\begin{aligned}
\ell_d(\kappa)
&=
-
\left[
q(\kappa)
-
\alpha
\log
\left(
\alpha+q(\kappa)
\right)
\right],
\\
q(\kappa)
&=
\sqrt{\alpha^2+\kappa^2},
\qquad
\alpha
=
\frac{d-1}{2}.
\end{aligned}
\label{eq:approx_log_normalizer}
\end{equation}
A $\kappa$-independent additive constant is omitted; it shifts all pairwise logits equally and cancels inside the softmax contrastive objective.
The implementation-consistent score is
\begin{equation}
s_{ij}^{\mathrm{PPK}}
=
\ell_d
\left(
\kappa_i^{\mathrm{img}}
\right)
+
\ell_d
\left(
\kappa_j^{\mathrm{txt}}
\right)
-
\ell_d
\left(
\rho_{ij}
\right).
\label{eq:implemented_ppk_score}
\end{equation}

For training, we optimize a bidirectional contrastive loss over this score matrix:
\begin{align*}
\mathcal{L}_{\mathrm{I2T}}^{\mathrm{PPK}}
&=
-\frac{1}{B}
\sum_{i=1}^{B}
\log
\frac{\exp(s_{ii}^{\mathrm{PPK}})}{\sum_{j=1}^{B} \exp(s_{ij}^{\mathrm{PPK}})},
\\
\mathcal{L}_{\mathrm{T2I}}^{\mathrm{PPK}}
&=
-\frac{1}{B}
\sum_{i=1}^{B}
\log
\frac{\exp(s_{ii}^{\mathrm{PPK}})}{\sum_{j=1}^{B} \exp(s_{ji}^{\mathrm{PPK}})}.
\end{align*}
The final objective is
\begin{equation}
\mathcal{L}_{\mathrm{vMFCLIP}}
=
\frac{\mathcal{L}_{\mathrm{I2T}}^{\mathrm{PPK}} + \mathcal{L}_{\mathrm{T2I}}^{\mathrm{PPK}}}{2}.
\label{eq:vMF-CLIP_loss}
\end{equation}
Through this objective, semantic direction and norm-derived concentration jointly affect image--text matching.

\section{Concentrations as Inverse Temperatures}
\label{sec:score_sensitivity}

We now analyze the implemented score $s_{ij}^{\mathrm{PPK}}$ (Eq.~\eqref{eq:implemented_ppk_score}) and show how the
two concentrations control learning and inference: together they
determine the local sensitivity of the matching score to directional
alignment, generalizing CLIP's single global logit scale to a
pair-specific quantity.
We derive the main results directly from the implemented score;
Appendix~\ref{app:secB} gives the corresponding analysis for the exact vMF PPK
and clarifies its theoretical relationship to standard cosine CLIP.

\subsection{Pair-Specific Score Sensitivity}
\label{sec:pair_sensitivity}
The analysis rests on the derivative of the approximate log normalizer,
the corresponding approximation to the vMF mean resultant length:
\begin{equation}
r_d(\kappa)
\equiv
-
\frac{\mathrm{d}}{\mathrm{d}\kappa}
\ell_d(\kappa)
=
\frac{
\kappa
}{
\alpha+
\sqrt{\alpha^2+\kappa^2}
}.
\label{eq:approx_mrl}
\end{equation}
Like the exact mean resultant length, $r_d(\kappa)$ increases
monotonically from $0$ toward $1$.

Only the term $-\ell_d(\rho_{ij})$ in
Eq.~\eqref{eq:implemented_ppk_score} depends on the directional
similarity.
Since
\begin{equation*}
\frac{
\mathrm{d}\rho_{ij}
}{
\mathrm{d}\cos\theta_{ij}
}
=
\frac{
\kappa_i^{\mathrm{img}}
\kappa_j^{\mathrm{txt}}
}{
\rho_{ij}
},
\end{equation*}
the chain rule gives
\begin{align}
\eta_{ij}
&\equiv
\frac{
\mathrm{d} s_{ij}^{\mathrm{PPK}}
}{
\mathrm{d}\cos\theta_{ij}
}
=
\frac{
\kappa_i^{\mathrm{img}}
\kappa_j^{\mathrm{txt}}
}{
\rho_{ij}
}
r_d(\rho_{ij})
\nonumber
\\
&=
\frac{
\kappa_i^{\mathrm{img}}
\kappa_j^{\mathrm{txt}}
}{
\alpha+
\sqrt{
\alpha^2+\rho_{ij}^{2}
}
}
\geq 0.
\label{eq:eta}
\end{align}
The inequality is strict when both endpoint concentrations are
positive.

We call $\eta_{ij}$ the pair-specific effective inverse temperature, the local counterpart of CLIP's global logit scale~\cite{wang2021behaviour}: a larger $\eta_{ij}$ yields a sharper, lower-temperature comparison.
Because $\rho_{ij}$ is symmetric in the two endpoints, the same sensitivity applies to both retrieval directions.

\paragraph{Training-time role.}
For the bidirectional vMF-CLIP objective, define the row- and column-normalized probabilities
$P_{ij}^{\mathrm{I2T}}=\exp(s_{ij}^{\mathrm{PPK}})/\sum_k\exp(s_{ik}^{\mathrm{PPK}})$ and
$P_{ij}^{\mathrm{T2I}}=\exp(s_{ij}^{\mathrm{PPK}})/\sum_k\exp(s_{kj}^{\mathrm{PPK}})$.
For a negative pair $j\neq i$, the gradient with respect to
directional similarity is
\begin{equation}
\frac{
\partial\mathcal{L}_{\mathrm{vMFCLIP}}
}{
\partial\cos\theta_{ij}
}
=
\underbrace{
\frac{
P_{ij}^{\mathrm{I2T}}
+
P_{ij}^{\mathrm{T2I}}
}{
2B
}
}_{\text{bidirectional hardness}}
\cdot
\underbrace{
\eta_{ij}
}_{\text{pair-specific inverse temperature}}.
\label{eq:directional_gradient}
\end{equation}
The first factor measures how strongly the pair is confused with the
positive pair in each retrieval direction; the second converts that
confusion into a directional gradient, mirroring the hardness-aware
weighting role of temperature in contrastive
losses~\cite{wang2021behaviour}---with CLIP's single global $\gamma$
replaced by a pair-varying sensitivity that modulates the gradient
assigned to hard negatives.

Additional properties are provided in
Appendix~\ref{app:secB}.
In particular, we show that, for nonnegative directional similarities,
the sensitivity increases with either endpoint concentration and is
upper-bounded by the less concentrated endpoint.

\subsection{Retrieval Sharpness at Inference}
The pair-level analysis above also has a distribution-level consequence at inference time.
In retrieval, one query is scored against every candidate in a gallery; the softmax over these scores defines the retrieval distribution $p_i\propto\exp(s_i)$, and its entropy $H$ measures how decisively the query resolves the gallery---low $H$ means the probability mass concentrates on a few candidates.
At the gallery level, the query's inverse temperature is $\bar\eta_q$, the mean of the pair sensitivities $\eta_{ij}$ (Eq.~\eqref{eq:eta}) over the candidates at their realized angles, and we ask how $H$ responds to it.
To isolate the query's effect from differences among the candidates themselves, we idealize the gallery: all candidates share a common concentration $\kappa_c$ and have arbitrary angles $\{\theta_i\}$.
The sensitivities then determine every score gap directly---since $\eta$ is by definition the derivative of the score with respect to directional similarity,
\begin{equation*}
s_i - s_j
=
\int_{\cos\theta_j}^{\cos\theta_i} \eta(t)\, \mathrm{d}t ,
\end{equation*}
where $\eta(t)$ is Eq.~\eqref{eq:eta} viewed as a function of the candidate similarity.
A pointwise higher sensitivity profile therefore widens every score gap in favor of the better-aligned candidate while preserving the ranking; the resulting retrieval distribution majorizes the original one, and because entropy is Schur-concave, $H$ can only fall.
Raising the query concentration is exactly such a pointwise raise of the profile (Appendix~\ref{app:secB} gives the full argument and quantifies how often the mild condition $\kappa_c+\kappa_q\cos\theta_i\ge0$ holds among realized similarities), and it raises $\bar\eta_q$ with it, so
\begin{equation}
\frac{\mathrm{d}H}{\mathrm{d}\bar\eta_q}
\;\le\;
0.
\label{eq:entropy_monotone}
\end{equation}
A query with a higher inverse temperature therefore resolves its gallery more sharply.
Together with Eq.~\eqref{eq:directional_gradient}, the reused norms control both how strongly each pair is learned and how sharply each query resolves its gallery.

\paragraph{Summary: the norm-to-temperature chain.}
Intuitively, queries with lower predictive entropy are expected to be more likely to succeed in retrieval.
Combining this intuition with the theoretical analysis in this section yields the following hypothesized chain linking discarded norms to retrieval behavior:
\begin{equation}
n\!\uparrow
\xrightarrow[\text{(assumption)}]{\text{Eq.~\eqref{eq:kappa_mapping}}}
\kappa\!\uparrow
\xrightarrow[\text{(exact)}]{\text{Eq.~\eqref{eq:eta}}}
\bar{\eta}\!\uparrow
\xrightarrow[\text{(idealized)}]{\text{Eq.~\eqref{eq:entropy_monotone}}}
H\!\downarrow
\xrightarrow{\text{empirical}}
\text{R@}10\!\uparrow.
\label{eq:chain}
\end{equation}
The first arrow is our monotone modeling assumption.
The second follows exactly, for nonnegative directional similarities, from the implemented score: Eq.~\eqref{eq:eta} defines the pairwise sensitivity $\eta_{ij}$, whose gallery average yields $\bar\eta$.
The third link, from $\bar\eta$ to $H$, holds when all candidates share one concentration; it is a per-query statement, not a cross-query law, although the same conclusion also holds on our data without this idealization.
The final link is an empirical association, which we examine for CC3M-trained ViT-B/32 models.

\begin{figure*}[t]
\centering
\includegraphics[width=0.9\textwidth]{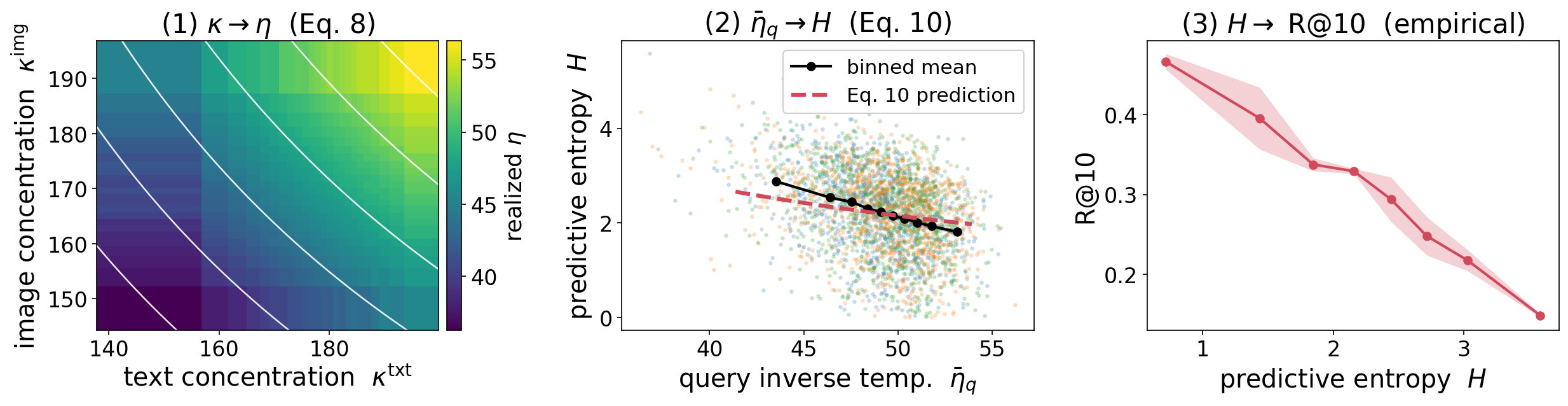}
\caption{
The norm-to-temperature chain (Eq.~\eqref{eq:chain}) on COCO (T2I, $c_0=0.3$; 3 seeds).
\textbf{(1)} Binned mean of the realized pair $\eta$ over the two concentrations (ground-truth pairs); white contours: Eq.~\eqref{eq:eta} at the mean realized angle.
\textbf{(2)} Query inverse temperature $\bar\eta_q$ vs.\ entropy $H$ (Pearson $-0.36{\pm}0.02$); black: binned means; red dashed: idealized prediction (Eq.~\eqref{eq:entropy_monotone}).
\textbf{(3)} Binned R@10 vs.\ $H$ ($0.47\!\to\!0.15$).
}
\label{fig:chain}
\end{figure*}

\section{Experiments}
We test whether useful concentrations emerge while semantic retrieval is preserved, whether model behavior reflects the proposed concentration role, and whether the resulting signal is practical.
Table~\ref{tab:retrieval_all} examines learning and retrieval preservation; Figure~\ref{fig:chain} verifies the links of the hypothesized chain (Eq.~\eqref{eq:chain}); Tables~\ref{tab:pair_verification} and~\ref{tab:pair_decomposition} test how learned magnitudes can be used and what each modality encodes.

\subsection{Experimental Setup}
\paragraph{Training setup.}
We compare vMF-CLIP with an OpenCLIP\footnote{\url{https://github.com/mlfoundations/open_clip}} baseline (ViT-B/32), both trained on CC3M (2,905,954 pairs); Appendix~\ref{app:secC} reports a different backbone.
Training uses AdamW for 30 epochs on one NVIDIA RTX 6000 Ada GPU, learning rate $5\times10^{-4}$, weight decay $0.1$, batch size $128$, and 10,000 warmup steps followed by a cosine schedule; results average three random seeds.
OpenCLIP uses the standard bidirectional contrastive objective; vMF-CLIP uses the PPK objective (Eq.~\ref{eq:vMF-CLIP_loss}) and norm-to-concentration mapping (Eq.~\ref{eq:kappa_mapping}) with $c_0=0.3$ unless stated otherwise.

\paragraph{Datasets and metrics.}
We evaluate on three retrieval benchmarks spanning distinct data distributions: COCO (val2017; 5,000 images, 25,014 captions) for everyday scenes closest to CC3M pretraining, Flickr30k (Karpathy test split; 1,000 images, 5,000 captions) for near-distribution replication, and our WIT-EN subset, built from the English portion of the official WIT test split~\cite{srinivasan2021wit} with 5,000 unique images and 6,865 multi-positive descriptions, for an entity-centric distribution shift.
No cross-benchmark near-duplicate images were found under our perceptual-hash criterion, and we report metrics macro-averaged over the three datasets, with per-dataset results in Table~\ref{tab:retrieval_perdataset} and Appendix~\ref{app:secE}.

\begin{figure}[t]
\centering
\includegraphics[width=\columnwidth]{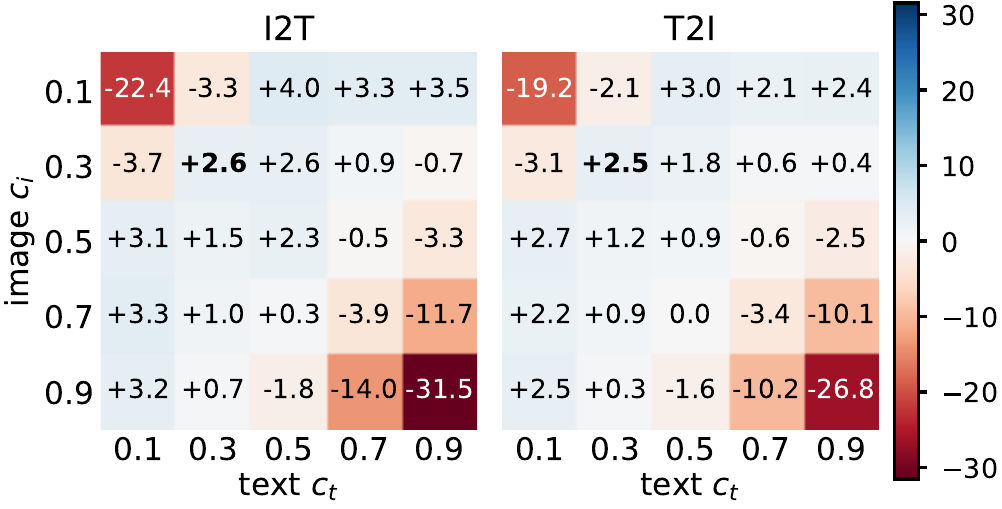}
\caption{
Sensitivity to the operating points $(c_i, c_t)$: R@10 difference (points) of vMF-CLIP PPK from OpenCLIP cosine, averaged over the three datasets (separate exploratory training runs; Appendix~\ref{app:secD}).
Bold: $c_i=c_t=0.3$, used in all other experiments.
}
\label{fig:c0_main}
\end{figure}

\paragraph{Operating point.}
$c_0=0.3$ was selected in early single-run comparisons of symmetric operating points and then held fixed; the $5\times5$ sweep of the image- and text-side operating points $(c_i,c_t)$ in Figure~\ref{fig:c0_main} was run afterward as a sensitivity analysis and played no role in the choice.
Performance is stable over a broad plateau of moderate operating points and degrades only when both are pushed to extremes ($(0.1,0.1)$ and $(0.9,0.9)$); $c_i=c_t=0.3$ lies well inside the plateau.
These failures are temperature mismatches: the induced inverse temperature at $\cos\theta=1$ is about $9\times$ below the OpenCLIP baseline's trained $\gamma=45.1$ at $(0.1,0.1)$ and $25\times$ above it at $(0.9,0.9)$, whereas $c_0=0.3$ gives about $42.0$, within $7\%$ of $\gamma$ (Appendix~\ref{app:secD}).

\paragraph{Evaluation and calibration.}
At evaluation, $\bar n$ is fixed per modality to a reference mean estimated once from held-out CC3M validation pairs with the frozen encoders; no test-set statistic enters any reported quantity.
Re-estimating $\bar n$ on each evaluation set changes verification AUROC by at most $0.015$ (typically below $0.005$) and PPK R@10 by less than $0.002$, altering no comparison or conclusion, even on WIT-EN, whose text norm scale differs by roughly $20\%$ from the training distribution.

We evaluate image-to-text and text-to-image retrieval with Recall@10 (R@10).
Post-hoc verification uses the retrieved pair's realized cosine and two norm-derived concentrations calibrated by that label-free per-modality mean.
All empirical sensitivity results evaluate the implementation-consistent $\eta$ in Eq.~\eqref{eq:eta} at the realized pair angle, matching the score optimized during training and used for PPK retrieval.

\begin{table}[t]
\centering
\small
\setlength{\tabcolsep}{4pt}
\begin{tabular}{llcc}
\toprule
Encoder & Score & I2T R@10 & T2I R@10 \\
\midrule
OpenCLIP & Cosine & 0.320{\scriptsize$\pm$0.002} & 0.277{\scriptsize$\pm$0.004} \\
OpenCLIP & PPK & 0.312{\scriptsize$\pm$0.003} & 0.278{\scriptsize$\pm$0.004} \\
NormTemp & NormTemp & 0.322{\scriptsize$\pm$0.004} & 0.274{\scriptsize$\pm$0.005} \\
vMF-CLIP & Cosine & 0.312{\scriptsize$\pm$0.007} & 0.289{\scriptsize$\pm$0.001} \\
vMF-CLIP & PPK & \textbf{0.342}{\scriptsize$\pm$0.004} & \textbf{0.295}{\scriptsize$\pm$0.001} \\
vMF-CLIP & +shuf.\ $\kappa$ & 0.306{\scriptsize$\pm$0.003} & 0.283{\scriptsize$\pm$0.002} \\
vMF-CLIP & +const.\ $\kappa$ & 0.312{\scriptsize$\pm$0.007} & 0.289{\scriptsize$\pm$0.001} \\
\midrule
\multicolumn{4}{@{}l}{\emph{ViT-B/16 (one seed)}} \\
OpenCLIP & Cosine & 0.408 & 0.346 \\
vMF-CLIP & Cosine & 0.382 & 0.352 \\
vMF-CLIP & PPK & \textbf{0.418} & \textbf{0.355} \\
\midrule
\multicolumn{4}{@{}l}{\emph{ViT-L/14 (one seed)}} \\
OpenCLIP & Cosine & 0.399 & 0.340 \\
vMF-CLIP & Cosine & 0.318 & 0.338 \\
vMF-CLIP & PPK & \textbf{0.414} & \textbf{0.356} \\
\bottomrule
\end{tabular}
\caption{
Cosine-retrieval preservation and concentration controls: R@10 averaged over COCO, Flickr30k, and WIT-EN (ViT-B/32: mean$\pm$sd, three seeds; larger backbones: one seed, Appendix~\ref{app:secC}).
\emph{OpenCLIP + PPK} applies PPK post hoc to frozen features; \emph{NormTemp} trains CLIP with norm-scaled cosine logits and retrieves with that score (Appendix~\ref{app:secG}); \emph{+shuf.\ $\kappa$} and \emph{+const.\ $\kappa$} ablate instance-wise concentration.
Bold: best per backbone.
}
\label{tab:retrieval_all}
\end{table}

\begin{table}[t]
\centering
\footnotesize
\setlength{\tabcolsep}{2.6pt}
\begin{tabular}{@{}llccccc@{}}
\toprule
& & \multicolumn{2}{c}{OpenCLIP} & \multicolumn{2}{c}{vMF-CLIP} & \\
\cmidrule(lr){3-4}\cmidrule(lr){5-6}
Dataset & Dir. & Cosine & PPK & Cosine & PPK & $\Delta$ [95\% CI] \\
\midrule
COCO & I2T & .347 & .331 & .325 & \textbf{.373} & $+$.026 [.018, .035] \\
     & T2I & .296 & .295 & .306 & \textbf{.316} & $+$.020 [.017, .024] \\
Flickr30k & I2T & .541 & .536 & .550 & \textbf{.573} & $+$.032 [.013, .050] \\
     & T2I & .462 & .466 & .488 & \textbf{.493} & $+$.032 [.023, .040] \\
WIT-EN & I2T & .073 & .069 & .062 & \textbf{.081} & $+$.008 [.004, .013] \\
     & T2I & .074 & .073 & .074 & \textbf{.077} & $+$.003 [$-$.002, .007] \\
\bottomrule
\end{tabular}
\caption{
Per-dataset R@10 (ViT-B/32, three-seed means).
$\Delta$: vMF-CLIP PPK minus OpenCLIP cosine, with a 95\% query-level paired-bootstrap CI. Bold: best per row.
}
\label{tab:retrieval_perdataset}
\end{table}

\subsection{Learning Concentrations, Preserving Retrieval}

We test whether vMF-CLIP learns useful feature-specific concentrations that improve PPK retrieval without degrading the semantic directions used for cosine retrieval, and whether applying the formulation post hoc to frozen OpenCLIP norms suffices.
Table~\ref{tab:retrieval_all} averages R@10 over the three datasets for OpenCLIP, post-hoc PPK on its frozen features, and vMF-CLIP variants preserving or disrupting instance-wise concentration.

\paragraph{Direction preservation and PPK gains.}
vMF-CLIP + Cosine is slightly lower than the OpenCLIP cosine baseline for I2T ($0.312$ vs.\ $0.320$) and higher for T2I ($0.289$ vs.\ $0.277$): the directions remain usable, while magnitude acquires a separate matching role\footnote{Zero-shot classification shows the same pattern: vMF-CLIP matches OpenCLIP with its native score (mean top-1 $0.338$ vs.\ $0.333$) and is slightly lower with directions alone ($0.320$; Appendix~\ref{app:secC}).}.
vMF-CLIP + PPK is the best encoder--score combination, also on every dataset and direction (Table~\ref{tab:retrieval_perdataset}) and on both larger backbones; the 95\% CI of its gain over OpenCLIP cosine excludes zero everywhere except WIT-EN T2I (Appendix~\ref{app:secE}).

\paragraph{Concentration controls.}
Frozen OpenCLIP + PPK does not improve on cosine, while shuffled $\kappa$ degrades retrieval, and constant $\kappa$ reduces the PPK ranking to the cosine ranking, matching direction-only performance.
Thus, the PPK formula alone is insufficient: its gain depends on instance-specific concentrations learned jointly with the directions and retained in their original pairings.
At the query level, PPK on frozen OpenCLIP features breaks about as many top-1 queries as it fixes, whereas on vMF-CLIP it fixes $2.8$ times as many top-1 I2T queries as it breaks (Appendix~\ref{app:secH}).
Appendix~\ref{app:secF} traces this learning in situ: while the baseline adapts a single global $\gamma$, vMF-CLIP more than doubles the spread of its pair temperatures; conversely, norms as a mere cosine temperature, without PPK, only match standard CLIP (NormTemp in Table~\ref{tab:retrieval_all}; Appendix~\ref{app:secG}).
Low-concentration samples receive about 10--20\% smaller inverse temperatures, yet they improve at the same pace as under the CLIP objective (text queries in the lowest quintile: in-batch top-1 $0.106\!\to\!0.380$ vs.\ $0.095\!\to\!0.367$ over 30 epochs; Appendix~\ref{app:secF}).

\begin{table}[t]
\centering
\small
\setlength{\tabcolsep}{4pt}
\begin{tabular}{@{}lcc@{}}
\toprule
Signal & I2T & T2I \\
\midrule

\multicolumn{3}{@{}l}{\emph{OpenCLIP: cosine retrieval} (pos.\ rate .103/.077)} \\

Query norm $n_q$ ($\equiv\kappa_q$)
& 0.541{\scriptsize$\pm$0.017}
& 0.636{\scriptsize$\pm$0.009} \\

Cand.\ norm $n_c$ ($\equiv\kappa_c$)
& 0.603{\scriptsize$\pm$0.008}
& 0.549{\scriptsize$\pm$0.017} \\

Cosine margin
& 0.578{\scriptsize$\pm$0.010}
& 0.643{\scriptsize$\pm$0.004} \\

Entropy
& \textbf{0.704}{\scriptsize$\pm$0.005}
& \textbf{0.733}{\scriptsize$\pm$0.004} \\

Pair $\eta$
& 0.606{\scriptsize$\pm$0.013}
& 0.645{\scriptsize$\pm$0.004} \\

\midrule
\multicolumn{3}{@{}l}{\emph{vMF-CLIP: cosine retrieval} (pos.\ rate .089/.080)} \\

Query norm $n_q$ ($\equiv\kappa_q$)
& 0.531{\scriptsize$\pm$0.021}
& 0.636{\scriptsize$\pm$0.005} \\

Cand.\ norm $n_c$ ($\equiv\kappa_c$)
& \textbf{0.721}{\scriptsize$\pm$0.018}
& 0.586{\scriptsize$\pm$0.002} \\

Cosine margin
& 0.579{\scriptsize$\pm$0.006}
& 0.636{\scriptsize$\pm$0.015} \\

Entropy
& 0.566{\scriptsize$\pm$0.022}
& 0.636{\scriptsize$\pm$0.002} \\

Pair $\eta$
& 0.697{\scriptsize$\pm$0.012}
& \textbf{0.660}{\scriptsize$\pm$0.007} \\

\midrule
\multicolumn{3}{@{}l}{\emph{vMF-CLIP: native PPK retrieval} (pos.\ rate .113/.086)} \\

Query norm $n_q$ ($\equiv\kappa_q$)
& 0.547{\scriptsize$\pm$0.012}
& 0.635{\scriptsize$\pm$0.007} \\

Cand.\ norm $n_c$ ($\equiv\kappa_c$)
& 0.606{\scriptsize$\pm$0.010}
& 0.526{\scriptsize$\pm$0.008} \\

PPK margin
& 0.601{\scriptsize$\pm$0.013}
& 0.652{\scriptsize$\pm$0.007} \\

PPK entropy
& \textbf{0.714}{\scriptsize$\pm$0.013}
& \textbf{0.752}{\scriptsize$\pm$0.005} \\

Pair $\eta$
& 0.608{\scriptsize$\pm$0.011}
& 0.624{\scriptsize$\pm$0.005} \\

\midrule
\multicolumn{3}{@{}l}{\emph{OpenCLIP: dedicated uncertainty estimators}} \\

Top-1 similarity
& 0.611{\scriptsize$\pm$0.003}
& 0.626{\scriptsize$\pm$0.001} \\

MC Dropout (50 passes)
& \textbf{0.713}{\scriptsize$\pm$0.018}
& \textbf{0.720}{\scriptsize$\pm$0.009} \\

Adv.\ stability (score grad.)
& 0.594{\scriptsize$\pm$0.009}
& 0.649{\scriptsize$\pm$0.001} \\

\bottomrule
\end{tabular}
\caption{
Top-1 match-verification AUROC averaged over the three datasets (mean$\pm$sd, three seeds), grouped by encoder and retrieval rule.
The first three blocks and top-1 similarity reuse the retrieval forward pass; MC Dropout and adversarial stability need the extra computation noted in parentheses.
Pair $\eta$ is Eq.~\eqref{eq:eta} at the realized angle; raw norms give the same AUROC as their concentrations ($\equiv$), since the mapping is monotone.
Pos.\ rate: top-1 accuracy (I2T/T2I), which differs across blocks.
Bold: pre-rounding best per block and column.
}
\label{tab:pair_verification}
\end{table}

\subsection{Tracing the Norm-to-Temperature Chain}
We trace each link of Eq.~\eqref{eq:chain} on COCO text-to-image retrieval: the first caption of each of the 5,000 images queries the 5,000-image gallery, scored with the implemented PPK score (Eq.~\eqref{eq:implemented_ppk_score}).

\paragraph{Pair-level sensitivity.}
Figure~\ref{fig:chain}~(1) instantiates Eq.~\eqref{eq:eta}: the realized pair inverse temperature increases along both modality concentrations and matches the theoretical surface at the mean realized angle---reusing the norms is what supplies the temperature.

\paragraph{Query-level sharpness.}
The entropy link (Eq.~\eqref{eq:entropy_monotone}) is a per-query statement, and we test it as such: evaluating the exact entropy derivative (Appendix~\ref{app:secB}) on the real, heterogeneous galleries---without the common-concentration idealization---yields $\mathrm{d}H/\mathrm{d}\bar\eta_q<0$ for every one of the 5{,}000 queries in all three seeds.
Figure~\ref{fig:chain}~(2) shows its cross-query manifestation: the binned entropy means (black curve) decrease monotonically in $\bar\eta_q$ in every decile and seed.
The red dashed prediction of the idealized setting behind Eq.~\eqref{eq:entropy_monotone}---a common candidate concentration with the realized angle geometry kept---closely tracks the binned means over the central deciles.
The empirical trend is slightly steeper at the extremes, indicating that queries with low concentrations also tend to face intrinsically harder candidate configurations.
The per-query dispersion (scatter) around these curves reflects each query's own configuration of competing candidates---their angles and heterogeneous concentrations---which no query-level scalar can fix; the middle link is thus tight on average and loose per query, as the theory itself anticipates.

\paragraph{Empirical retrieval reliability.}
Figure~\ref{fig:chain}~(3) shows the final, deliberately empirical link: flatter queries recover their ground-truth partners less reliably (binned R@10 $0.47\!\to\!0.15$), a property of the trained model rather than a consequence of the temperature algebra.
This link is an association, not a lever on accuracy.
Raising both vMF densities in the PPK to a power $\lambda$ from $1$ to $4$ (no retraining; Appendix~\ref{app:secB}) lowers I2T $H$ from $2.79$ to $0.23$, yet R@10 does not improve (I2T $0.342$--$0.347$; T2I $0.295\!\to\!0.280$).
Sharpening alone thus does not explain the observed gains, which rely on pair-varying $\kappa$ (constant $\kappa$ reduces PPK to cosine, Table~\ref{tab:retrieval_all}).

\subsection{Low-Cost Top-1 Match Verification}

\paragraph{Verification protocol.}
We test whether endpoint magnitudes are useful after retrieval.
Verification is post hoc: each block's retrieval rule (cosine or PPK) selects the top-1 candidate, whose binary correctness each confidence signal must predict (AUROC).
Pair $\eta$ uses only that pair's already-computed cosine and two calibrated concentrations---no top-1--top-2 margin, score distribution, or additional forward pass.

\paragraph{Cosine-selected pairs.}
Table~\ref{tab:pair_verification} compares pair $\eta$ with standard score confidence and \citet{gomez2025overtop1}'s top-1 similarity, MC Dropout, and adversarial-stability estimators.
In the primary comparison (vMF-CLIP, cosine-selected top-1), pair $\eta$ clearly exceeds both cosine margin and entropy in both directions.
Its advantage is therefore not generally better score confidence; the PPK objective organizes reliability in magnitudes that cosine retrieval discards.

Cost--performance favors I2T: pair $\eta$ exceeds top-1 similarity and linearized adversarial stability in both directions, is also competitive with single-pass OpenCLIP entropy for I2T, and nearly matches 50-pass MC Dropout there; for T2I, entropy and MC Dropout remain stronger.
Thus, concentration is not universally superior, but is a strong, inexpensive I2T post-hoc verification signal.\footnote{Appendix~\ref{app:secH} also compares probabilistic models trained under our protocol (ProLIP~\cite{chun2025prolip}, PCME++~\cite{chun2024pcmepp}, ProbVLM~\cite{Upadhyay_2023_ICCV}).}

\paragraph{Effect of joint training.}
Post-hoc OpenCLIP norms further show that training shapes this property: under identical cosine retrieval, pair $\eta$ is markedly stronger on vMF-CLIP than on frozen OpenCLIP features, especially for I2T.
The gain thus cannot come from the vMF formula alone, while OpenCLIP's solid T2I result suggests that conventional CLIP already contains some text-side reliability.

\paragraph{PPK-selected pairs.}
Under native PPK retrieval, PPK entropy is strongest and pair $\eta$ falls behind, consistent with concentration already shaping the ranking and score distribution.
PPK entropy is also the best selective predictor, and its single pass comes within $0.015$ AUROC of 50-pass MC Dropout on vMF-CLIP (AUROC $0.714$/$0.752$ vs.\ $0.729$/$0.749$; Appendix~\ref{app:secH}).
When cosine ignores concentration, the norms remain an independent post-hoc signal; when PPK uses it, entropy expresses the same information more effectively through the full distribution; Appendix~\ref{app:secH} quantifies the residual information $\eta$ still adds to each PPK confidence signal.
Because $\eta$ needs only the pair, it suits pair-level checks such as data filtering or caption verification; when a full ranked list is available, PPK entropy is preferable.
$\eta$ combines the two norms and the cosine in closed form and carries nothing beyond them, yet without any fitting it recovers most of the AUROC of a labeled probe on these three inputs (I2T $0.697$ vs.\ $0.732$; Appendix~\ref{app:secA}).

\subsection{Modality-Wise Concentration Analysis}
\begin{table}[t]
\centering
\small
\setlength{\tabcolsep}{2.5pt}
\begin{tabular}{lcccccc}
\toprule
& \multicolumn{3}{c}{I2T}
& \multicolumn{3}{c}{T2I} \\
\cmidrule(lr){2-4}
\cmidrule(lr){5-7}
Signal & COCO & F30k & WIT & COCO & F30k & WIT \\
\midrule
\multicolumn{7}{l}{\emph{Top-1 selected by PPK}} \\
query $\kappa_q$ ($\equiv n_q$)
& 0.551 & 0.568 & 0.522
& \textbf{0.578} & 0.569 & \textbf{0.757} \\
cand.\ $\kappa_c$ ($\equiv n_c$)
& 0.596 & 0.583 & \textbf{0.639}
& 0.518 & 0.548 & 0.513 \\
pair $\eta$
& \textbf{0.602} & \textbf{0.594} & 0.627
& 0.565 & \textbf{0.573} & 0.733 \\
shuf.\ $\kappa$ (control)
& 0.506 & 0.484 & 0.530
& 0.501 & 0.484 & 0.514 \\
\midrule
\multicolumn{7}{l}{\emph{Top-1 selected by cosine}} \\
query $\kappa_q$ ($\equiv n_q$)
& 0.536 & 0.556 & 0.500
& 0.580 & 0.560 & \textbf{0.767} \\
cand.\ $\kappa_c$ ($\equiv n_c$)
& \textbf{0.716} & \textbf{0.678} & \textbf{0.768}
& 0.589 & 0.600 & 0.569 \\
pair $\eta$
& 0.695 & 0.666 & 0.730
& \textbf{0.615} & \textbf{0.603} & 0.762 \\
shuf.\ $\kappa$ (control)
& 0.503 & 0.487 & 0.494
& 0.502 & 0.488 & 0.501 \\
\bottomrule
\end{tabular}
\caption{
Concentration-signal decomposition: verification AUROC of each side's $\kappa$, coupled $\eta$ (Eq.~\eqref{eq:eta}), and a shuffled-$\kappa$ control (concentrations permuted, angles kept).
Top-1 by PPK (top) or cosine (bottom); 3-seed means.
$\equiv$: the raw norm gives the identical AUROC (monotone mapping).
Bold: best per block and column, excluding the control.
}
\label{tab:pair_decomposition}
\end{table}

\paragraph{Single-side and coupled signals.}
Table~\ref{tab:pair_decomposition} localizes the asymmetry between the two single-side concentrations: the text side is the more informative of the two in 10 of 12 dataset--direction--selection settings---candidate $\kappa_c$ beats query $\kappa_q$ in all six I2T settings, and query $\kappa_q$ beats candidate $\kappa_c$ in four of six T2I settings.
The shuffled control collapses every setting to near chance, so learned concentrations, not the retained cosine, drive the pair signal.
Coupled $\eta$ attains the highest six-condition average under both selection rules, but not uniformly: for cosine-selected I2T, candidate $\kappa_c$ alone beats $\eta$ on all three datasets.

\paragraph{Interpreting the text-side asymmetry.}
Our experiments establish the controlled asymmetry; its cause remains open.
One measured link is that text concentration is higher when the other captions of the same image agree with it (Spearman $0.22$--$0.28$ on COCO and Flickr30k), i.e., it tracks paraphrase consistency.
A related modality asymmetry is reported for pretrained vision--language models, where uncertainty is modeled on the text side~\cite{NEURIPS2025_af835bd1}.
This matches the pattern: I2T verification gains a strong retrieved-caption signal, while T2I already has it on the query side.

\section{Conclusion}
CLIP normalization preserves direction but removes magnitude from image--text matching.
vMF-CLIP turns that uninterpreted by-product into vMF concentration through PPK learning, giving magnitude a concrete role in pairwise score sensitivity and hard-negative weighting.
As derived, learned concentrations act as pair-specific inverse temperatures that modulate hard-negative gradients and, as traced along the chain, sharpen retrieval distributions.
Directions remain usable for cosine retrieval, slightly lower for I2T and higher for T2I.
Post-hoc, shuffled, and constant controls show that this role is learned, not formula-imposed.
Low-cost verification shows that discarded norms can become a useful cross-modal representation channel.

\paragraph{Limitations.}
Our findings are established for CC3M-trained models (2.9M pairs, mainly ViT-B/32); the larger-backbone and batch-1024 runs (Appendix~\ref{app:secC}) use one seed without further tuning.
Concentrations enter by a modeling choice: PPK training repurposes them for retrieval reliability rather than dispersion, which they track only modestly (Appendix~\ref{app:secA}), so they serve as an ordinal reliability signal, not a calibrated estimate of dispersion.
The link from entropy to retrieval success is an empirical association rather than a lever on accuracy (Appendix~\ref{app:secB}).


\section{Acknowledgments}
This work was supported by JST, PRESTO Grant Number JPMJPR2366, Japan.

\bibliography{aaai2027}


\onecolumn
\renewcommand{\thefigure}{Ap.\arabic{figure}}
\renewcommand{\thetable}{Ap.\arabic{table}}
\renewcommand{\theequation}{Ap.\arabic{equation}}
\setcounter{figure}{0}
\setcounter{table}{0}
\setcounter{equation}{0}
\newcounter{appsec}
\renewcommand{\theappsec}{\Alph{appsec}}

\makeatletter
\begingroup
  \renewcommand\newcounter[1]{}%
  \renewcommand\newsavebox[1]{}%
  \renewcommand\newlength[1]{}%
  \let\@maketitle\arxivSavedAtMaketitle
  \def\twocolumn[#1]{#1\par}%
  \title{Appendix}
  \author{    Shota Sato,
    Hajime Kiyama,
    Tosho Hirasawa,
    Mamoru Komachi}
  \affiliations{    Hitotsubashi University\\
    \{shota, hajime, tosho, komachi\}@scl.sds.hit-u.ac.jp}
  \arxivSavedMaketitle
\endgroup
\makeatother
\section{Claims and Supporting Evidence}

\begin{table}[h]
\centering
\small
\renewcommand{\arraystretch}{1.15}
\newcommand{\grp}[1]{\multicolumn{3}{@{}l}{\emph{#1}}\tabularnewline}
\newcommand{\rr}{\raggedright}
\begin{tabular}{@{}p{0.43\textwidth}p{0.18\textwidth}p{0.34\textwidth}@{}}
\toprule
Claim & \rr Main paper & \rr Appendix \tabularnewline
\midrule
\grp{Mechanism}
Concentrations set pair-specific inverse temperatures. & \rr Eq.~\eqref{eq:eta} (exact); Fig.~\ref{fig:chain}(1) & \rr \ref{app:secB} \tabularnewline
A higher query sensitivity sharpens the retrieval distribution. & \rr Eq.~\eqref{eq:entropy_monotone}; Fig.~\ref{fig:chain}(2) & \rr \ref{app:secB} (proof) \tabularnewline
Flatter queries retrieve less reliably (association only). & \rr Fig.~\ref{fig:chain}(3) & \rr \ref{app:secB} (interventions) \tabularnewline
\midrule
\grp{Retrieval}
PPK with learned concentrations improves retrieval. & \rr Tables~\ref{tab:retrieval_all}, \ref{tab:retrieval_perdataset} & \rr \ref{app:secE} (significance); \ref{app:secH} (error decomposition) \tabularnewline
The gain needs learned, pair-varying concentrations. & \rr Table~\ref{tab:retrieval_all} & \rr \ref{app:secF}; \ref{app:secG} (NormTemp) \tabularnewline
Directions remain usable (I2T slightly lower, T2I higher). & \rr Table~\ref{tab:retrieval_all} & \rr \ref{app:secC} (zero-shot); \ref{app:secE} (significance) \tabularnewline
The results are robust to the setting. & \rr Fig.~\ref{fig:c0_main} ($c_0$) & \rr \ref{app:secC} (backbone, batch size); \ref{app:secD} ($c_0$); \ref{app:secF} (low $\kappa$) \tabularnewline
\midrule
\grp{Reliability signal}
Concentrations are a low-cost reliability signal. & \rr Tables~\ref{tab:pair_verification}, \ref{tab:pair_decomposition} & \rr \ref{app:secA} (probes); \ref{app:secH} (calibration) \tabularnewline
The text side carries most of the signal; its cause is open. & \rr Table~\ref{tab:pair_decomposition} & \rr \ref{app:secA} (dispersion) \tabularnewline
\midrule
\grp{Scope}
Not a claim of state-of-the-art retrieval. & \rr -- & \rr \ref{app:secH} (probabilistic baselines) \tabularnewline
\bottomrule
\end{tabular}
\caption{
Where each claim of the main paper is supported.
All results are for CC3M-trained models (ViT-B/32 unless noted in Appendix~\ref{app:secC}).
}
\label{tab:app_claims}
\end{table}

\FloatBarrier
\section{A. Feature Norms as a Reliability Signal}
\refstepcounter{appsec}\label{app:secA}

\begin{figure}[h]
\centering
\begin{minipage}{0.48\columnwidth}
\centering
\includegraphics[keepaspectratio, width=\linewidth]
{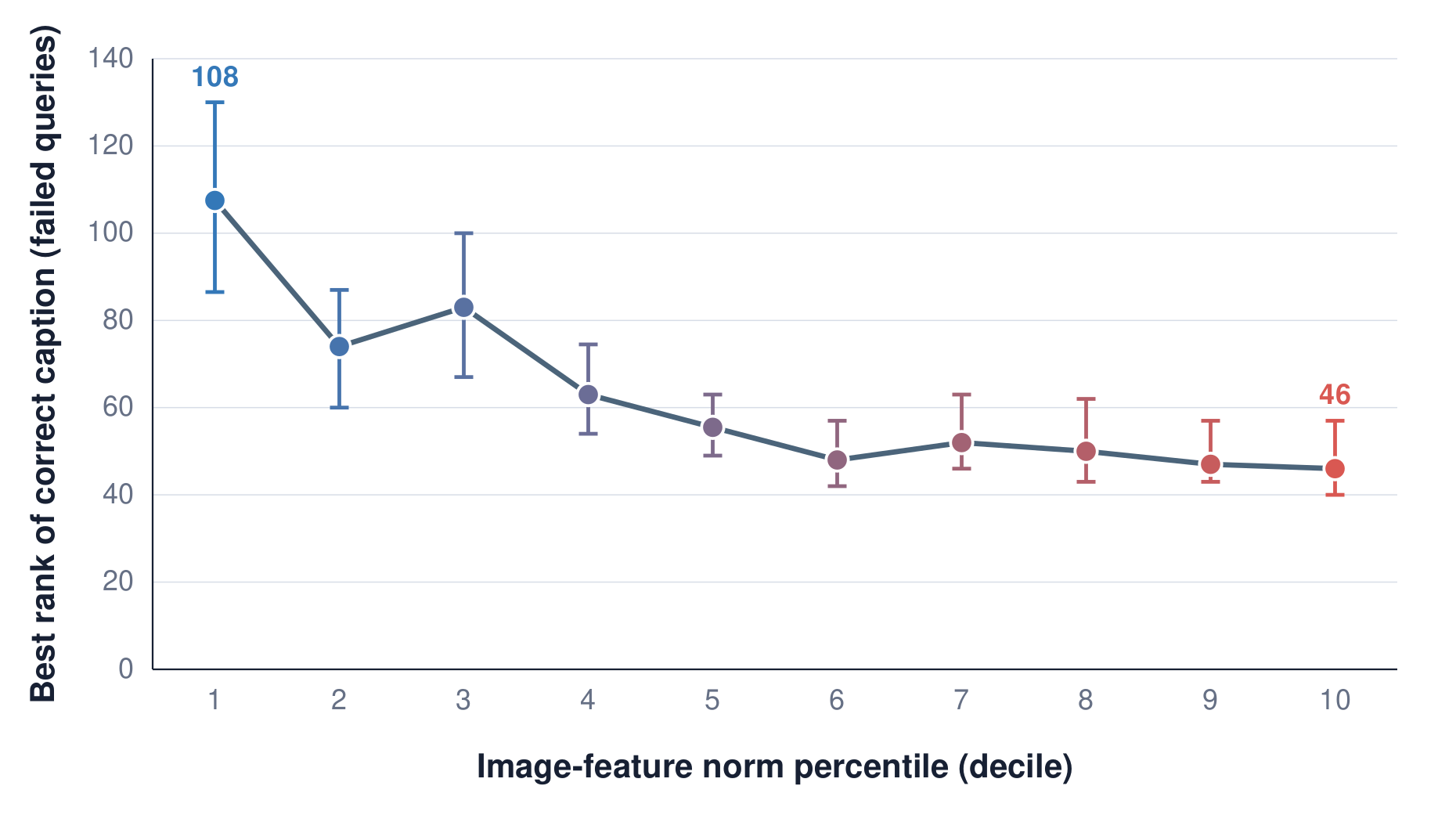}
\end{minipage}
\hfill
\begin{minipage}{0.48\columnwidth}
\centering
\includegraphics[keepaspectratio, width=\linewidth]
{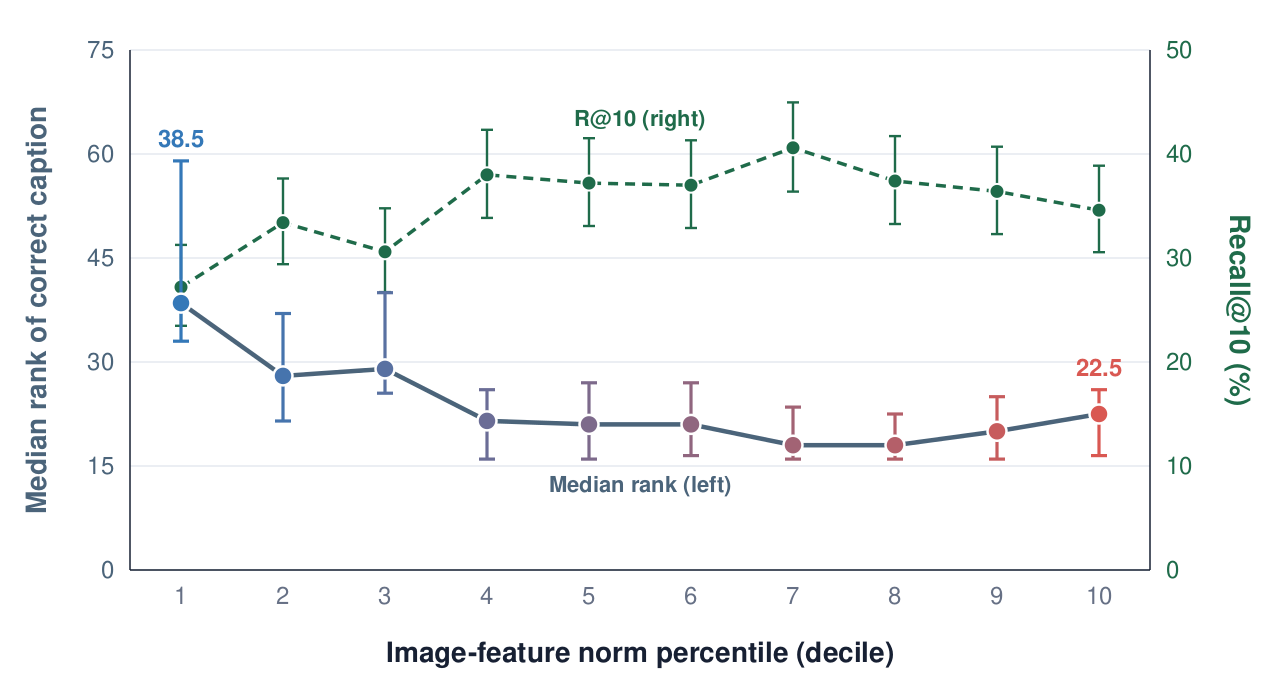}
\end{minipage}
\caption{
Left: severity of OpenCLIP image-to-text retrieval failures by image-feature norm (MS COCO, 5{,}000 queries). Among Failure@10 queries---the same condition as Figure~\ref{fig:failure} in the main paper---we plot the median rank of the best ground-truth caption per pre-normalized image-norm decile.
Right: median rank of the correct caption and Recall@10, by image-feature norm decile, over all 5{,}000 queries (i.e.\ without conditioning on Failure@10).
Error bars in both panels are bootstrap 95\% confidence intervals of the median.
}
\label{fig:app_failure_severity}
\label{fig:app_allqueries_rank_recall}
\end{figure}

Figure~\ref{fig:failure} in the main paper illustrates the motivating observation with individual examples; here we quantify it over all queries.
For each of the 5{,}000 COCO image-to-text queries of a single OpenCLIP baseline run trained with the main paper's recipe (the same run as in Figure~\ref{fig:failure}), we bin queries into deciles of the pre-normalized image-feature norm and, among queries whose ground-truth captions all fall outside the top 10 (Failure@10), measure how deep the best ground-truth caption sinks in the ranking (Figure~\ref{fig:app_failure_severity}, left).
The pattern is systematic: the median rank of the correct caption is $108$ in the lowest-norm decile versus $46$ in the highest, and the bottom $20\%$ of norms buries the correct caption about $1.85\times$ deeper than the top $20\%$ (median rank $87$ vs.\ $47$).

The same trend holds without conditioning on failure: over all queries, the median rank of the best ground-truth caption falls from $38.5$ in the lowest-norm decile to around $20$ from the fourth decile on, and Recall@10 rises from $27.2\%$ to $34.6\%$ (Figure~\ref{fig:app_allqueries_rank_recall}, right).
Low-norm images thus not only fail more often, but fail more severely, consistent with the reliability interpretation of the feature norm developed in the main paper.

\FloatBarrier
\subsection{Norm Equivalence and Probes}

Because the norm-to-concentration mapping is monotone, each single-side $\kappa$ has exactly the AUROC of its raw norm (Tables~\ref{tab:pair_verification} and~\ref{tab:pair_decomposition} mark these signals with $\equiv$).
We therefore ask which pair signals carry information beyond the two norms, using 5-fold out-of-fold logistic probes on top-1 correctness (Table~\ref{tab:app_probes}).

\begin{table}[h]
\centering
\small
\setlength{\tabcolsep}{5pt}
\begin{tabular}{@{}lcccccc@{}}
\toprule
& \multicolumn{2}{c}{OpenCLIP, cosine} & \multicolumn{2}{c}{vMF-CLIP, cosine} & \multicolumn{2}{c}{vMF-CLIP, PPK} \\
\cmidrule(lr){2-3}\cmidrule(lr){4-5}\cmidrule(l){6-7}
Inputs / signal & I2T & T2I & I2T & T2I & I2T & T2I \\
\midrule
\multicolumn{7}{@{}l}{\emph{Learned logistic probes}} \\
cosine & 0.609 & 0.625 & 0.533 & 0.566 & 0.531 & 0.567 \\
$\log n_q$, $\log n_c$ & 0.606 & 0.646 & 0.720 & 0.667 & 0.615 & 0.638 \\
$\log n_q$, $\log n_c$, cosine & 0.641 & 0.662 & 0.732 & 0.685 & 0.648 & 0.661 \\
$\log n_q$, $\log n_c$, cosine, $\eta$ & 0.641 & 0.662 & 0.732 & 0.685 & 0.648 & 0.661 \\
\midrule
\multicolumn{7}{@{}l}{\emph{Direct signals (no fitting)}} \\
pair $\eta$ & 0.606 & 0.645 & 0.697 & 0.660 & 0.608 & 0.624 \\
entropy & 0.704 & 0.733 & 0.566 & 0.636 & 0.714 & 0.752 \\
\bottomrule
\end{tabular}
\caption{
AUROC for top-1 correctness using out-of-fold logistic probes and direct signals without fitting (three-dataset macro-average, three seeds).
}
\label{tab:app_probes}
\end{table}

Pair $\eta$ adds nothing beyond the two norms and the cosine, which it combines in closed form; it recovers most of the labeled probe's AUROC without any fitting (I2T $0.697$ vs.\ $0.732$).
Entropy and margin (Table~\ref{tab:pair_verification}) go beyond the pair because they use the other gallery scores.
Training makes the norms more informative: the same norm-and-cosine probe rises from $0.641$/$0.662$ on OpenCLIP to $0.732$/$0.685$ on vMF-CLIP, and the candidate norm alone from $0.603$ to $0.721$ for I2T.
Evaluated on the same top-1 pairs, vMF-CLIP norms are better than OpenCLIP norms for I2T (e.g., $0.720$ vs.\ $0.599$ on vMF-CLIP's cosine top-1 pairs) and comparable for T2I ($0.667$ vs.\ $0.642$ on the same pairs, $0.634$ vs.\ $0.646$ on OpenCLIP's).

\subsection{Concentration and Realized Dispersion}

The main paper treats the norm as the concentration by a modeling choice.
Here we measure how far the learned concentrations track observable dispersion (Table~\ref{tab:app_dispersion}).
For each caption, \emph{co-caption agreement} is the cosine to the mean of the other captions of the same image; \emph{kNN concentration} is the resultant length of its 10 nearest same-modality neighbours; for each image, \emph{augmentation stability} is the resultant length of its embedding directions under 10 light augmentations (random resized crop 0.6--1, flip, color jitter 0.2), and \emph{caption-group resultant length} is that of its captions' embedding directions.

\begin{table}[h]
\centering
\small
\setlength{\tabcolsep}{5pt}
\begin{tabular}{@{}lcccc@{}}
\toprule
& \multicolumn{2}{c}{COCO} & \multicolumn{2}{c}{Flickr30k} \\
\cmidrule(lr){2-3}\cmidrule(l){4-5}
Spearman $\rho$ with $\kappa$ (or norm) & OpenCLIP & vMF-CLIP & OpenCLIP & vMF-CLIP \\
\midrule
text: co-caption agreement & 0.418 & 0.223 & 0.451 & 0.276 \\
text: kNN concentration & 0.448 & 0.085 & 0.498 & 0.139 \\
image: augmentation stability & 0.485 & 0.211 & 0.427 & 0.264 \\
image: caption-group resultant length & 0.078 & 0.044 & 0.065 & 0.037 \\
\midrule
caption-group resultant length (median) & 0.832 & 0.826 & 0.790 & 0.780 \\
\bottomrule
\end{tabular}
\caption{
Correlation of each side's concentration with dispersion proxies (three seeds; OpenCLIP columns use its raw norms).
}
\label{tab:app_dispersion}
\end{table}

All text-side correlations are positive with image-level bootstrap intervals excluding zero in every seed (vMF-CLIP co-caption agreement: COCO $0.19$--$0.25$, Flickr30k $0.25$--$0.30$), and image concentrations track augmentation stability; the image--caption-group correlation is near zero for both models.
The learned concentrations, however, track these proxies less than OpenCLIP's raw norms do (the difference is significant in every seed), while the angular geometry is essentially unchanged (caption-group resultant length $0.826$ vs.\ $0.832$ on COCO).
PPK training thus repurposes the norms for retrieval reliability rather than reshaping the angles; we therefore present the concentration as an ordinal reliability signal, not a calibrated estimate of dispersion.

\section{B. Additional Analysis of Pair-Specific Score Sensitivity}
\refstepcounter{appsec}\label{app:secB}
\label{app:exact_ppk_analysis}

This section provides additional theoretical results supporting the
pair-specific score-sensitivity analysis in the main paper.
We first prove the monotonicity and cross-modal upper bound of the
implemented sensitivity.
We then derive the corresponding results for the exact vMF probability
product kernel and clarify its theoretical relationship to standard
cosine CLIP.

\subsection{Properties of the Implemented Sensitivity}

Recall that the score sensitivity used in our implementation is
\begin{equation}
\eta_{ij}
=
\frac{
\kappa_i^{\mathrm{img}}
\kappa_j^{\mathrm{txt}}
}{
\alpha+
\sqrt{
\alpha^2+\rho_{ij}^{2}
}
},
\qquad
\alpha
=
\frac{d-1}{2},
\label{eq:app_implemented_eta}
\end{equation}
where
\begin{equation*}
\rho_{ij}^{2}
=
\left(
\kappa_i^{\mathrm{img}}
\right)^2
+
\left(
\kappa_j^{\mathrm{txt}}
\right)^2
+
2
\kappa_i^{\mathrm{img}}
\kappa_j^{\mathrm{txt}}
\cos\theta_{ij}.
\end{equation*}

\paragraph{Monotonicity.}
For nonnegative directional similarities,
$\cos\theta_{ij}\geq0$, the sensitivity increases with either endpoint
concentration.

To see this, let
\begin{equation*}
a
=
\kappa_i^{\mathrm{img}},
\qquad
b
=
\kappa_j^{\mathrm{txt}},
\qquad
x
=
\cos\theta_{ij},
\end{equation*}
and define
\begin{equation*}
S
=
\sqrt{
\alpha^2+a^2+b^2+2abx
}.
\end{equation*}
Equation~\eqref{eq:app_implemented_eta} can then be written as
\begin{equation*}
\eta(a,b,x)
=
\frac{
ab
}{
\alpha+S
}.
\end{equation*}
Differentiating with respect to $a$ gives
\begin{equation*}
\frac{
\partial\eta
}{
\partial a
}
=
\frac{
b
\left[
\alpha
+
\frac{
\alpha^2+b^2+abx
}{
S
}
\right]
}{
\left(
\alpha+S
\right)^2
}.
\end{equation*}
For $a,b\geq0$ and $x\geq0$, every term on the right-hand side is
nonnegative.
The derivative is strictly positive when $b>0$.
By symmetry, $\partial\eta/\partial b$ is also nonnegative and is
strictly positive when $a>0$.
Thus, in the nonnegative-similarity regime, increasing either endpoint
concentration increases the pair-specific score sensitivity.

\paragraph{Cross-modal upper bound.}
When $\cos\theta_{ij}\geq0$,
\begin{equation*}
\rho_{ij}^{2}
\geq
\left(
\kappa_i^{\mathrm{img}}
\right)^2
+
\left(
\kappa_j^{\mathrm{txt}}
\right)^2,
\end{equation*}
and therefore
\begin{equation*}
\rho_{ij}
\geq
\max
\left(
\kappa_i^{\mathrm{img}},
\kappa_j^{\mathrm{txt}}
\right).
\end{equation*}
Moreover,
\begin{equation*}
\alpha+
\sqrt{
\alpha^2+\rho_{ij}^{2}
}
\geq
\rho_{ij}.
\end{equation*}
It follows that
\begin{equation}
\eta_{ij}
\leq
\frac{
\kappa_i^{\mathrm{img}}
\kappa_j^{\mathrm{txt}}
}{
\rho_{ij}
}
\leq
\frac{
\kappa_i^{\mathrm{img}}
\kappa_j^{\mathrm{txt}}
}{
\max
\left(
\kappa_i^{\mathrm{img}},
\kappa_j^{\mathrm{txt}}
\right)
}
=
\min
\left(
\kappa_i^{\mathrm{img}},
\kappa_j^{\mathrm{txt}}
\right).
\label{eq:app_implemented_bound}
\end{equation}
Thus, even if one endpoint is highly concentrated, the less
concentrated endpoint limits the pair-specific score sensitivity.

\subsection{Exact vMF Probability Product Kernel}

The normalization constant of a $d$-dimensional vMF distribution is
\begin{equation}
C_d(\kappa)
=
\frac{
\kappa^{d/2-1}
}{
(2\pi)^{d/2}
I_{d/2-1}(\kappa)
},
\label{eq:app_exact_vmf_normalizer}
\end{equation}
where $I_\nu$ denotes the modified Bessel function of the first kind.

The exact vMF mean resultant length is
\begin{equation*}
R(\kappa)
=
\frac{
I_{d/2}(\kappa)
}{
I_{d/2-1}(\kappa)
}.
\end{equation*}
It satisfies
\begin{equation}
\frac{\mathrm{d}}{\mathrm{d}\kappa}
\log C_d(\kappa)
=
-R(\kappa),
\label{eq:app_normalizer_derivative}
\end{equation}
and increases monotonically from $0$ toward $1$ as $\kappa$ increases.

For an image distribution
\begin{equation*}
p_i^{\mathrm{img}}(e)
=
C_d
\left(
\kappa_i^{\mathrm{img}}
\right)
\exp
\left[
\kappa_i^{\mathrm{img}}
\left(
\mu_i^{\mathrm{img}}
\right)^\top e
\right]
\end{equation*}
and a text distribution
\begin{equation*}
p_j^{\mathrm{txt}}(e)
=
C_d
\left(
\kappa_j^{\mathrm{txt}}
\right)
\exp
\left[
\kappa_j^{\mathrm{txt}}
\left(
\mu_j^{\mathrm{txt}}
\right)^\top e
\right],
\end{equation*}
their probability product kernel with exponent one is
\begin{equation*}
K_{ij}
=
\int_{\mathbb{S}^{d-1}}
p_i^{\mathrm{img}}(e)
p_j^{\mathrm{txt}}(e)
\,\mathrm{d}e
=
\frac{
C_d
\left(
\kappa_i^{\mathrm{img}}
\right)
C_d
\left(
\kappa_j^{\mathrm{txt}}
\right)
}{
C_d
\left(
\rho_{ij}
\right)
},
\end{equation*}
where
\begin{equation*}
\rho_{ij}
=
\sqrt{
\left(
\kappa_i^{\mathrm{img}}
\right)^2
+
\left(
\kappa_j^{\mathrm{txt}}
\right)^2
+
2
\kappa_i^{\mathrm{img}}
\kappa_j^{\mathrm{txt}}
\cos\theta_{ij}
},
\qquad
\cos\theta_{ij}
=
\left(
\mu_i^{\mathrm{img}}
\right)^\top
\mu_j^{\mathrm{txt}}.
\end{equation*}
The corresponding exact log score is
\begin{equation}
s_{ij}^{\mathrm{exact}}
=
\log C_d
\left(
\kappa_i^{\mathrm{img}}
\right)
+
\log C_d
\left(
\kappa_j^{\mathrm{txt}}
\right)
-
\log C_d
\left(
\rho_{ij}
\right).
\label{eq:app_exact_log_ppk}
\end{equation}

\subsection{Exact Pair-Specific Sensitivity}

Only the final term in Eq.~\eqref{eq:app_exact_log_ppk} depends on
$\cos\theta_{ij}$.
Using
\begin{equation*}
\frac{
\mathrm{d}\rho_{ij}
}{
\mathrm{d}\cos\theta_{ij}
}
=
\frac{
\kappa_i^{\mathrm{img}}
\kappa_j^{\mathrm{txt}}
}{
\rho_{ij}
}
\end{equation*}
and Eq.~\eqref{eq:app_normalizer_derivative}, we obtain
\begin{equation}
\eta_{ij}^{\mathrm{exact}}
\equiv
\frac{
\mathrm{d} s_{ij}^{\mathrm{exact}}
}{
\mathrm{d}\cos\theta_{ij}
}
=
\frac{
\kappa_i^{\mathrm{img}}
\kappa_j^{\mathrm{txt}}
}{
\rho_{ij}
}
R(\rho_{ij})
\geq0.
\label{eq:app_exact_eta}
\end{equation}
The inequality is strict when both endpoint concentrations are
positive.

Thus, the two endpoint concentrations jointly determine the local
sensitivity of the exact PPK score to directional alignment.
As in the implemented approximation, this sensitivity is symmetric in
the image and text endpoints and is shared by the two retrieval
directions.

For the bidirectional contrastive objective, define
\begin{equation*}
P_{ij,\mathrm{exact}}^{\mathrm{I2T}}
=
\frac{
\exp
\left(
s_{ij}^{\mathrm{exact}}
\right)
}{
\sum_k
\exp
\left(
s_{ik}^{\mathrm{exact}}
\right)
},
\qquad
P_{ij,\mathrm{exact}}^{\mathrm{T2I}}
=
\frac{
\exp
\left(
s_{ij}^{\mathrm{exact}}
\right)
}{
\sum_k
\exp
\left(
s_{kj}^{\mathrm{exact}}
\right)
}.
\end{equation*}
For a negative pair $j\neq i$,
\begin{equation*}
\frac{
\partial\mathcal{L}_{\mathrm{exact}}
}{
\partial\cos\theta_{ij}
}
=
\frac{
P_{ij,\mathrm{exact}}^{\mathrm{I2T}}
+
P_{ij,\mathrm{exact}}^{\mathrm{T2I}}
}{
2B
}
\cdot
\eta_{ij}^{\mathrm{exact}}.
\end{equation*}
The exact-vMF gradient therefore admits the same decomposition into
bidirectional hardness and a pair-specific inverse-temperature factor
as the implemented approximation.

Both directional gradients treat the two concentrations as fixed
coordinates.
Since the embeddings determine $\cos\theta_{ij}$ and the
concentrations jointly, the full parameter gradient also contains a
path through $\partial\mathcal{L}/\partial\kappa$ that reshapes the
pair-specific temperatures themselves.
Our analysis isolates the directional component, which governs how
pairs are pulled together or apart; the concentration-side dynamics
are traced empirically in Appendix~\ref{app:secF}, where training more
than doubles the instance-wise spread of the pair temperatures.

\subsection{Properties of the Exact Sensitivity}

\paragraph{Monotonicity.}
For $\cos\theta_{ij}\geq0$, $\rho_{ij}$ increases with either endpoint
concentration.
In the same regime, the factor
\begin{equation*}
\frac{
\kappa_i^{\mathrm{img}}
\kappa_j^{\mathrm{txt}}
}{
\rho_{ij}
}
\end{equation*}
also increases with either concentration.

For example, using
\begin{equation*}
a
=
\kappa_i^{\mathrm{img}},
\qquad
b
=
\kappa_j^{\mathrm{txt}},
\qquad
x
=
\cos\theta_{ij},
\end{equation*}
we have
\begin{equation*}
\frac{\partial}{\partial a}
\left(
\frac{ab}{\rho_{ij}}
\right)
=
\frac{
b^2
\left(
b+ax
\right)
}{
\rho_{ij}^{3}
}
\geq0
\qquad
\text{for }
x\geq0.
\end{equation*}
The corresponding derivative with respect to $b$ is nonnegative by
symmetry.
Since $R(\rho_{ij})$ is also monotonically increasing,
$\eta_{ij}^{\mathrm{exact}}$ increases with either endpoint
concentration for nonnegative directional similarities.

\paragraph{Cross-modal upper bound.}
For $\cos\theta_{ij}\geq0$,
\begin{equation*}
\rho_{ij}
\geq
\max
\left(
\kappa_i^{\mathrm{img}},
\kappa_j^{\mathrm{txt}}
\right).
\end{equation*}
Because
\begin{equation*}
0
\leq
R(\rho_{ij})
<
1,
\end{equation*}
Eq.~\eqref{eq:app_exact_eta} gives
\begin{equation*}
\eta_{ij}^{\mathrm{exact}}
\leq
\frac{
\kappa_i^{\mathrm{img}}
\kappa_j^{\mathrm{txt}}
}{
\rho_{ij}
}
\leq
\min
\left(
\kappa_i^{\mathrm{img}},
\kappa_j^{\mathrm{txt}}
\right).
\end{equation*}
Thus, the lower endpoint concentration also bounds the local
sensitivity of the exact PPK score.

\subsection{Relation to the Implemented Approximation}

The exact and implemented sensitivity expressions differ in the
function multiplying
\begin{equation*}
\frac{
\kappa_i^{\mathrm{img}}
\kappa_j^{\mathrm{txt}}
}{
\rho_{ij}
}.
\end{equation*}
Specifically, the exact PPK gives
\begin{equation*}
\eta_{ij}^{\mathrm{exact}}
=
\frac{
\kappa_i^{\mathrm{img}}
\kappa_j^{\mathrm{txt}}
}{
\rho_{ij}
}
R(\rho_{ij}),
\end{equation*}
whereas the implementation uses
\begin{equation*}
\eta_{ij}
=
\frac{
\kappa_i^{\mathrm{img}}
\kappa_j^{\mathrm{txt}}
}{
\rho_{ij}
}
r_d(\rho_{ij}),
\end{equation*}
with
\begin{equation*}
r_d(\kappa)
=
\frac{
\kappa
}{
\alpha+
\sqrt{
\alpha^2+\kappa^2
}
}.
\end{equation*}

Both $R$ and $r_d$ are nonnegative, bounded above by one, and
monotonically increasing.
Consequently, in the nonnegative-similarity regime analyzed above,
both formulations yield the same structural conclusions:
the two endpoint concentrations jointly determine pair-specific score
sensitivity, the sensitivity modulates hard-negative gradients, and
the less concentrated endpoint limits the pair-level response.

\paragraph{Numerical self-consistency of the two approximations.}
The main paper's norm-to-$\kappa$ mapping,
\begin{equation}
\kappa(c) = \frac{c(d-c^2)}{1-c^2},
\label{eq:app_kappa_mapping}
\end{equation}
is the standard Banerjee approximate inverse of the exact mean
resultant length $R$, applied to the calibrated relative norm $c$ as
if it were an empirically observed resultant length.
Since $r_d$ is a different closed-form approximation to the same $R$,
it is natural to ask whether $r_d(\kappa(c))$ recovers $c$.
Table~\ref{tab:app_mrl_recovery} evaluates this at the sweep's five
operating points: numerically, $r_d(\kappa(c))$ recovers $c$ closely,
with absolute error below $5\times10^{-4}$ throughout, shrinking toward
both ends of the range.

\begin{table}[h]
\centering
\small
\begin{tabular}{@{}ccccc@{}}
\toprule
$c_0$ & $\kappa(c_0)$ & $r_d(\kappa(c_0))$ & $r_d(\kappa(c_0))-c_0$ \\
\midrule
0.1 & 51.7 & 0.10019 & 0.00019 \\
0.3 & 168.8 & 0.30045 & 0.00045 \\
0.5 & 341.2 & 0.50044 & 0.00044 \\
0.7 & 702.1 & 0.70024 & 0.00024 \\
0.9 & 2421.4 & 0.90004 & 0.00004 \\
\bottomrule
\end{tabular}
\caption{
Recovery of the calibrated relative norm $c_0$ after pushing
$\kappa(c_0)$ (Eq.~\eqref{eq:app_kappa_mapping}) back through the
implemented resultant-length approximation $r_d$, at the five
operating points used throughout the $c_0$ sweep (Appendix~\ref{app:secD}).
}
\label{tab:app_mrl_recovery}
\end{table}

This confirms that reading $c$ as an empirical resultant length---the
single posited step in the main paper's construction---is numerically
consistent with the resultant-length approximation the implementation
itself relies on for score sensitivity.

\subsection{Theoretical Correspondence to Cosine CLIP}

Standard CLIP compares normalized image and text features using
\begin{equation*}
s_{ij}^{\mathrm{cos}}
=
\gamma\cos\theta_{ij},
\end{equation*}
where $\gamma$ is a single global logit scale.
Its sensitivity to directional similarity is therefore constant:
\begin{equation}
\frac{
\mathrm{d} s_{ij}^{\mathrm{cos}}
}{
\mathrm{d}\cos\theta_{ij}
}
=
\gamma.
\label{eq:app_cosine_sensitivity}
\end{equation}

By contrast, both the exact and implemented PPK scores have
pair-specific local sensitivities.
To relate these sensitivities theoretically to the constant slope of
cosine CLIP, consider the symmetric, fully aligned reference case
\begin{equation*}
\kappa_i^{\mathrm{img}}
=
\kappa_j^{\mathrm{txt}}
=
\kappa,
\qquad
\cos\theta_{ij}
=
1.
\end{equation*}
At this reference point,
\begin{equation*}
\rho_{ij}
=
2\kappa.
\end{equation*}

For the exact vMF PPK,
\begin{equation*}
\left.
\eta_{ij}^{\mathrm{exact}}
\right|_{
\substack{
\kappa_i^{\mathrm{img}}
=
\kappa_j^{\mathrm{txt}}
=
\kappa
\\
\cos\theta_{ij}=1
}
}
=
\frac{\kappa}{2}
R(2\kappa)
\longrightarrow
\frac{\kappa}{2}
\qquad
\text{as }
\kappa\to\infty.
\end{equation*}

For the implemented approximation,
\begin{equation*}
\left.
\eta_{ij}
\right|_{
\substack{
\kappa_i^{\mathrm{img}}
=
\kappa_j^{\mathrm{txt}}
=
\kappa
\\
\cos\theta_{ij}=1
}
}
=
\frac{
\kappa^2
}{
\alpha+
\sqrt{
\alpha^2+4\kappa^2
}
}
\longrightarrow
\frac{\kappa}{2}
\qquad
\text{as }
\kappa\to\infty.
\end{equation*}

Comparing these limits with Eq.~\eqref{eq:app_cosine_sensitivity},
the local slopes of both the exact and implemented PPK scores approach
that of cosine CLIP with
\begin{equation*}
\gamma
=
\frac{\kappa}{2}
\end{equation*}
in the equal-concentration, high-concentration limit.

This correspondence concerns the local sensitivities of the score
functions, not a global equality between the PPK and cosine scores.
The choice $\cos\theta_{ij}=1$ provides a canonical reference point for
comparing slopes and does not assume that observed image--text pairs
are perfectly aligned.
It is also unrelated to the implemented inference procedure and is
included only to clarify the theoretical relationship between the vMF
PPK formulation and standard cosine CLIP.

\subsection{Query Concentration Monotonically Sharpens the Retrieval Distribution}
\label{app:entropy_monotone}

We prove the inference-time claim of the main text: under the
implemented score, increasing the query-side concentration
monotonically decreases the entropy of the query-conditioned retrieval
distribution when the gallery candidates share a common concentration.

\paragraph{Setting.}
Fix a query (text side, without loss of generality) with concentration
$\kappa_q$ and unit direction $\mu_q$, and a gallery of $N$ candidates
with common concentration $\kappa_c$ and arbitrary directions, so that
candidate $i$ has realized similarity $c_i=\cos\theta_i\in[-1,1]$.
The implemented score of candidate $i$ is
\begin{equation*}
s_i
=
\ell_d(\kappa_c)
+
\ell_d(\kappa_q)
-
\ell_d(\rho_i),
\qquad
\rho_i
=
\sqrt{\kappa_q^2+\kappa_c^2+2\kappa_q\kappa_c c_i},
\end{equation*}
and the retrieval distribution is $p_i=\exp(s_i)/\sum_k\exp(s_k)$ with
entropy $H=-\sum_i p_i\log p_i$.

\paragraph{Majorization argument.}
With a common candidate concentration, write
$F(c)=-\ell_d(\rho(c))$ with
$\rho(c)=\sqrt{\kappa_q^2+\kappa_c^2+2\kappa_q\kappa_c c}$, so that
$s_i=F(c_i)$ up to candidate-independent terms and $F'(c)=\eta(c)$,
the pair sensitivity at angle $c$.
Let $\tilde F$ denote the score function at a larger query
concentration $\tilde\kappa_q>\kappa_q$.
By the Remark below, $\tilde F'(c)=\tilde\eta(c)\ge\eta(c)=F'(c)$
throughout the realized angle range whenever
$\kappa_c+\kappa_q c\ge0$ there, so $\tilde F-F$ is non-decreasing and,
for any two candidates with $c_i\ge c_j$,
\begin{equation*}
\tilde s_i-\tilde s_j
=
\int_{c_j}^{c_i}\tilde\eta(c)\,\mathrm{d}c
\;\ge\;
\int_{c_j}^{c_i}\eta(c)\,\mathrm{d}c
=
s_i-s_j
\;\ge\;
0:
\end{equation*}
every score gap widens while the ranking is preserved.
For the softmax weights this gives
$\tilde p_i/\tilde p_j\ge p_i/p_j$ whenever $p_i\ge p_j$;
equivalently, with candidates sorted by score, the ratio
$\tilde p_i/p_i$ is non-increasing along the ranking.
A standard partial-sum argument then yields
$\sum_{i\le k}\tilde p_{(i)}\ge\sum_{i\le k}p_{(i)}$ for every $k$,
i.e., $\tilde p$ majorizes $p$.
Since Shannon entropy is Schur-concave, $H(\tilde p)\le H(p)$---and the
same holds for any Schur-concave uncertainty measure.
Because $\bar\eta_q$ increases with $\kappa_q$ (Remark below), $H$ is
monotonically non-increasing in $\bar\eta_q$, as stated in the main
text.

\paragraph{Covariance identity.}
An equivalent derivative form is useful for evaluating the sign of the
entropy response directly, including on real galleries with
heterogeneous candidate concentrations.
Write $\dot s_i=\partial s_i/\partial\kappa_q$ and let
$\mathbb{E}_p$ and $\operatorname{Cov}_p$ denote mean and covariance
under $p$.
From $H=\log Z-\sum_i p_i s_i$ with $Z=\sum_i \exp(s_i)$, using
$\dot p_i = p_i(\dot s_i-\mathbb{E}_p[\dot s])$,
\begin{equation}
\frac{\mathrm{d}H}{\mathrm{d}\kappa_q}
=
\mathbb{E}_p[\dot s]
-
\operatorname{Cov}_p(s,\dot s)
-
\mathbb{E}_p[\dot s]
=
-\operatorname{Cov}_p(s,\dot s).
\label{eq:app_entropy_cov}
\end{equation}
This identity holds for any smooth score family.

\paragraph{Comonotonicity.}
Additive terms that are constant across candidates affect neither $p$
nor the covariance, so we may replace $s_i$ by $-\ell_d(\rho_i)$ and
$\dot s_i$ by its candidate-dependent part.
Since $\ell_d'=-r_d<0$ and $\rho_i$ is increasing in $c_i$, the score
$s_i$ is increasing in $c_i$.
For the derivative,
\begin{equation*}
\dot s_i
=
-r_d(\kappa_q)
+
r_d(\rho_i)\,
\frac{\kappa_q+\kappa_c c_i}{\rho_i}
=
-r_d(\kappa_q)
+
g(c_i),
\end{equation*}
with
\begin{equation*}
g(c)
=
\frac{\kappa_q+\kappa_c c}{\alpha+\sqrt{\alpha^2+\rho(c)^2}}.
\end{equation*}
Differentiating, the sign of $g'(c)$ equals the sign of
\begin{equation*}
\kappa_c
\left[
\alpha+\sqrt{\alpha^2+\rho^2}
-
\frac{\kappa_q\left(\kappa_q+\kappa_c c\right)}{\sqrt{\alpha^2+\rho^2}}
\right].
\end{equation*}
Whenever $\kappa_c+\kappa_q c\ge 0$,
\begin{equation*}
\kappa_q\left(\kappa_q+\kappa_c c\right)
=
\rho^2-\kappa_c\left(\kappa_c+\kappa_q c\right)
\le
\rho^2
\le
\sqrt{\alpha^2+\rho^2}\cdot\sqrt{\alpha^2+\rho^2},
\end{equation*}
so the bracket is at least $\alpha>0$ and $g$ is increasing in $c$.
The condition $\kappa_c+\kappa_q c\ge 0$ requires only
$c\ge -\kappa_c/\kappa_q$, and holds for all nonnegative similarities
regardless of the two concentrations' magnitudes.
Across our trained models (3 seeds $\times$ 3 evaluation sets, with the
same held-out CC3M calibration as all reported results), realized
concentrations lie in $\kappa\in[84,215]$, and the condition
$\cos\theta\ge-\kappa_c/\kappa_q$ holds for \emph{every} realized
query--candidate pair in both retrieval directions ($4.9\times10^{8}$
pairs in total): the smallest realized margin
$\cos\theta+\kappa_c/\kappa_q$ is $0.20$, even though the global
minimum cosine reaches $-0.54$, because the most negative similarities
never co-occur with extreme concentration ratios.  The same holds under
per-evaluation-set calibration (smallest margin $0.20$).

\paragraph{Conclusion.}
Both $s_i$ and $\dot s_i$ are increasing functions of the single scalar
$c_i$.
For any two comonotone functions $f,g$ of a common random variable $X$,
$\operatorname{Cov}(f(X),g(X))\ge 0$ (Chebyshev's association
inequality), applied here with $X=c_i$ distributed according to $p$.
Hence $\operatorname{Cov}_p(s,\dot s)\ge 0$ and, by
Eq.~\eqref{eq:app_entropy_cov},
\begin{equation*}
\frac{\mathrm{d}H}{\mathrm{d}\kappa_q}\le 0 .
\end{equation*}
Increasing the query concentration therefore monotonically sharpens the
query-conditioned retrieval distribution.

\paragraph{Reparameterization to $\bar\eta_q$.}
The main text states this response in terms of the query-level inverse
temperature $\bar\eta_q=\frac{1}{N}\sum_i\eta_i$, the gallery mean of
the pair sensitivities at the realized angles.
By the Remark below, each $\eta_i$ is strictly increasing in
$\kappa_q$ whenever $\kappa_c+\kappa_q c_i\ge0$ at that candidate, so
$\mathrm{d}\bar\eta_q/\mathrm{d}\kappa_q
=
\frac{1}{N}\sum_i\partial\eta_i/\partial\kappa_q>0$,
and the chain rule converts Eq.~\eqref{eq:app_entropy_cov} into
\begin{equation}
\frac{\mathrm{d}H}{\mathrm{d}\bar\eta_q}
=
-\,
\frac{
\operatorname{Cov}_p(s,\dot s)
}{
\mathrm{d}\bar\eta_q/\mathrm{d}\kappa_q
}
\;\le\;
0,
\label{eq:app_entropy_eta}
\end{equation}
the form stated in the main text.
Both the covariance and the reparameterization factor remain
well-defined when the candidate concentrations are heterogeneous; the
score is then no longer a function of the angle alone, so the
comonotonicity guarantee above no longer applies, but
Eq.~\eqref{eq:app_entropy_eta} can still be evaluated exactly per
query.
This is the quantity computed on the real galleries in the
Experiments section, where it is negative for every query.

\paragraph{Remark: monotonicity of $\eta$ in $\kappa_q$ under the same condition.}
The main text also uses that each pair sensitivity is strictly
increasing in the query concentration under the condition
$\kappa_c+\kappa_q c\ge0$, which extends the nonnegative-similarity
monotonicity result above.
With $S=\sqrt{\alpha^2+\rho^2}$ and
$\eta=\kappa_q\kappa_c/(\alpha+S)$, the sign of
$\partial\eta/\partial\kappa_q$ equals the sign of
\begin{equation*}
(\alpha+S)S
-
\kappa_q\left(\kappa_q+\kappa_c c\right)
=
\alpha S
+
\alpha^2
+
\kappa_c\left(\kappa_c+\kappa_q c\right),
\end{equation*}
using $S^2=\alpha^2+\rho^2$ and
$\rho^2=\kappa_q^2+\kappa_c^2+2\kappa_q\kappa_c c$.
Whenever $\kappa_c+\kappa_q c\ge0$, the right-hand side is at least
$\alpha S+\alpha^2>0$, so $\eta$ is strictly increasing in $\kappa_q$;
consequently the query-level inverse temperature
$\bar\eta_q$, the gallery mean of $\eta$ at the realized angles, is an
increasing reparameterization of $\kappa_q$.

\FloatBarrier
\subsection{Interventions on Retrieval Entropy}

Figure~\ref{fig:chain}(3) shows that queries with lower retrieval entropy tend to retrieve their ground-truth partners more reliably.
To distinguish this cross-query association from the effect of changing retrieval sharpness for a given query, we intervene on the trained vMF-CLIP models without retraining, on the same galleries (three-dataset macro-average, three seeds).

\paragraph{Logit scaling and query concentration.}
Scaling the PPK logits by a logit scaling factor from $0.25$ to $4$ changes I2T entropy from $8.0$ to $0.5$ but leaves every ranking unchanged.
Scaling only the query concentrations $\kappa_q$ by the same factors changes I2T entropy from $7.8$ to $0.9$ while I2T R@10 moves within $-0.006$ to $+0.003$ (it is slightly higher for \emph{lower} $\kappa_q$) and T2I R@10 within $\pm0.002$.

\paragraph{PPK exponent.}
Raising the vMF densities to a power $\lambda$ gives the closed-form score $\lambda\ell(\kappa_i)+\lambda\ell(\kappa_j)-\ell(\lambda\rho_{ij})$, which changes both sharpness and ranking (Table~\ref{tab:app_lambda}).

\begin{table}[h]
\centering
\small
\setlength{\tabcolsep}{5pt}
\begin{tabular}{@{}lccccccc@{}}
\toprule
$\lambda$ & 0.25 & 0.5 & 0.75 & 1 & 1.5 & 2 & 4 \\
\midrule
I2T $H$ & 8.77 & 7.45 & 4.93 & 2.79 & 1.18 & 0.68 & 0.23 \\
I2T R@10 & 0.019 & 0.209 & 0.321 & 0.342 & 0.347 & 0.346 & 0.342 \\
I2T top-1 changed & 99.7\% & 83.4\% & 35.6\% & 0 & 28.9\% & 38.8\% & 49.2\% \\
\midrule
T2I $H$ & 7.75 & 6.44 & 4.11 & 2.45 & 1.03 & 0.59 & 0.20 \\
T2I R@10 & 0.105 & 0.251 & 0.289 & 0.295 & 0.292 & 0.287 & 0.280 \\
\bottomrule
\end{tabular}
\caption{
PPK exponent sweep on the trained vMF-CLIP models ($\lambda=1$ is the trained score).
}
\label{tab:app_lambda}
\end{table}

Below $\lambda=1$, entropy increases and recall decreases; above it, entropy falls by an order of magnitude at $\lambda=4$, while R@10 remains nearly unchanged for I2T and declines for T2I.
These results distinguish retrieval sharpness as an indicator of reliability from sharpening as a means of improving retrieval.
While post-hoc sharpening alone does not guarantee higher retrieval accuracy, the cross-query association in Figure~\ref{fig:chain}(3), together with the verification results in Table~\ref{tab:pair_verification}, supports the use of retrieval entropy as a reliability signal under the learned PPK score.
These findings are consistent with the concentration controls in Table~\ref{tab:retrieval_all}: the gain comes from learned, instance-specific concentrations rather than from sharper retrieval distributions per se.

\section{C. Other Model Backbones and Settings}
\refstepcounter{appsec}\label{app:secC}

\subsection{Other Model Backbones}

The main paper uses ViT-B/32 encoders.
Here we repeat the encoder--score comparison of Table~\ref{tab:retrieval_all} of the main
paper with larger backbones, ViT-B/16 and ViT-L/14, trained on CC3M
with the same recipe and operating point ($30$ epochs, batch size
$128$, learning rate $5\times10^{-4}$, $c_0=0.3$; one seed per
backbone).
Table~\ref{tab:app_backbones} reports R@10 averaged over COCO,
Flickr30k, and WIT-EN, using the same evaluation pipeline as Table~\ref{tab:retrieval_all}.
For ViT-B/16, the conclusions of the main paper carry over: vMF-CLIP
with its native PPK score is the best encoder--score combination in
both directions, post-hoc PPK on frozen OpenCLIP features does not
improve over cosine, and shuffled or constant $\kappa$ underperform
the learned concentrations.
ViT-L/14 shows the same ranking---vMF-CLIP PPK remains the best
encoder--score combination in both directions, and shuffled $\kappa$
is again the weakest variant---but cosine-retrieval direction
preservation is markedly weaker at this scale: vMF-CLIP cosine trails
the OpenCLIP cosine baseline by $0.081$ R@10 for I2T, versus gaps of
$0.008$ at ViT-B/32 and $0.026$ at ViT-B/16.
With a single seed and CC3M's $2.9$M pairs likely undersized for a
$300$M-parameter encoder at only $30$ epochs, we read this as reduced
convergence at this scale rather than a failure of direction
preservation in principle.

\begin{table}[h]
\centering
\small
\caption{
Encoder--score comparison of Table~\ref{tab:retrieval_all} of the main paper for larger
backbones: R@10 averaged over COCO, Flickr30k, and WIT-EN (single
seed per backbone).
Score rows follow Table~\ref{tab:retrieval_all} of the main paper.
Bold marks the best encoder--score combination per column.
}
\label{tab:app_backbones}
\setlength{\tabcolsep}{4pt}
\begin{tabular}{llcccc}
\toprule
& & \multicolumn{2}{c}{ViT-B/16}
& \multicolumn{2}{c}{ViT-L/14} \\
\cmidrule(lr){3-4}\cmidrule(l){5-6}
Encoder & Score & I2T & T2I & I2T & T2I \\
\midrule
OpenCLIP & Cosine & 0.408 & 0.346 & 0.399 & 0.340 \\
OpenCLIP & PPK & 0.387 & 0.345 & 0.379 & 0.342 \\
vMF-CLIP & Cosine & 0.382 & 0.352 & 0.318 & 0.338 \\
vMF-CLIP & PPK & \textbf{0.418} & \textbf{0.355} & \textbf{0.414} & \textbf{0.356} \\
vMF-CLIP & +shuf.\ $\kappa$ & 0.375 & 0.347 & 0.295 & 0.323 \\
vMF-CLIP & +const.\ $\kappa$ & 0.382 & 0.352 & 0.318 & 0.338 \\
\bottomrule
\end{tabular}
\end{table}

\FloatBarrier
\subsection{Zero-Shot Classification}

\begin{table}[h]
\centering
\small
\setlength{\tabcolsep}{5pt}
\begin{tabular}{@{}llcccccc@{}}
\toprule
Encoder & Score & CIFAR-10 & CIFAR-100 & STL-10 & Food-101 & EuroSAT & Mean \\
\midrule
OpenCLIP & cosine & 0.491 & 0.214 & 0.727 & 0.084 & 0.149 & 0.333{\scriptsize$\pm$0.015} \\
OpenCLIP & PPK & 0.493 & 0.217 & 0.726 & 0.084 & 0.143 & 0.333{\scriptsize$\pm$0.011} \\
vMF-CLIP & cosine & 0.460 & 0.202 & 0.705 & 0.071 & 0.163 & 0.320{\scriptsize$\pm$0.021} \\
vMF-CLIP & PPK & 0.477 & 0.229 & 0.735 & 0.084 & 0.163 & \textbf{0.338}{\scriptsize$\pm$0.013} \\
\bottomrule
\end{tabular}
\caption{
Zero-shot top-1 accuracy (one prompt template, mean over three seeds).
}
\label{tab:app_zeroshot}
\end{table}

Zero-shot transfer is not harmed (Table~\ref{tab:app_zeroshot}): with its native score, vMF-CLIP matches OpenCLIP (mean $0.338$ vs.\ $0.333$, within seed variation), while its directions alone are slightly lower ($0.320$), mirroring the I2T cosine drop in retrieval.
Absolute accuracies are low at CC3M scale, and per-dataset seed variation is large (e.g., CIFAR-10 sd $0.064$ for OpenCLIP).

\FloatBarrier
\subsection{Large-Batch Training}

\begin{table}[h]
\centering
\small
\setlength{\tabcolsep}{6pt}
\begin{tabular}{@{}lcccc@{}}
\toprule
& & & \multicolumn{2}{c}{R@10 (I2T / T2I)} \\
\cmidrule(l){4-5}
Setting & Batch & Learning rate & OpenCLIP, cosine & vMF-CLIP, PPK \\
\midrule
main setting & 128 & $5\times10^{-4}$ & 0.320 / 0.273 & 0.345 / 0.295 \\
same learning rate & 1024 & $5\times10^{-4}$ & 0.319 / 0.252 & 0.314 / 0.256 \\
scaled learning rate ($\times\sqrt{8}$) & 1024 & $1.4\times10^{-3}$ & 0.059 / 0.046 & 0.340 / 0.279 \\
\bottomrule
\end{tabular}
\caption{
Batch-size scaling (seed 0, 30 epochs, warmup scaled to 1{,}250 steps; three-dataset macro-average).
}
\label{tab:app_batch}
\end{table}

vMF-CLIP trains stably at batch 1024 under both learning rates (Table~\ref{tab:app_batch}).
With the learning rate unchanged, the PPK gain vanishes; with the learning rate scaled by $\sqrt{8}$, vMF-CLIP nearly recovers its batch-128 retrieval, whereas OpenCLIP's loss stays near the chance level ($\ln 1024\approx6.9$) at about 6 for some 20 epochs.
These runs use one seed and no further tuning of either model, so we read them as evidence of vMF-CLIP's training stability rather than as a scaling result.

\section{D. Sweeping $c_0$}
\refstepcounter{appsec}\label{app:secD}

\begin{figure*}[h]
\centering
\includegraphics[keepaspectratio, width=0.82\textwidth]
{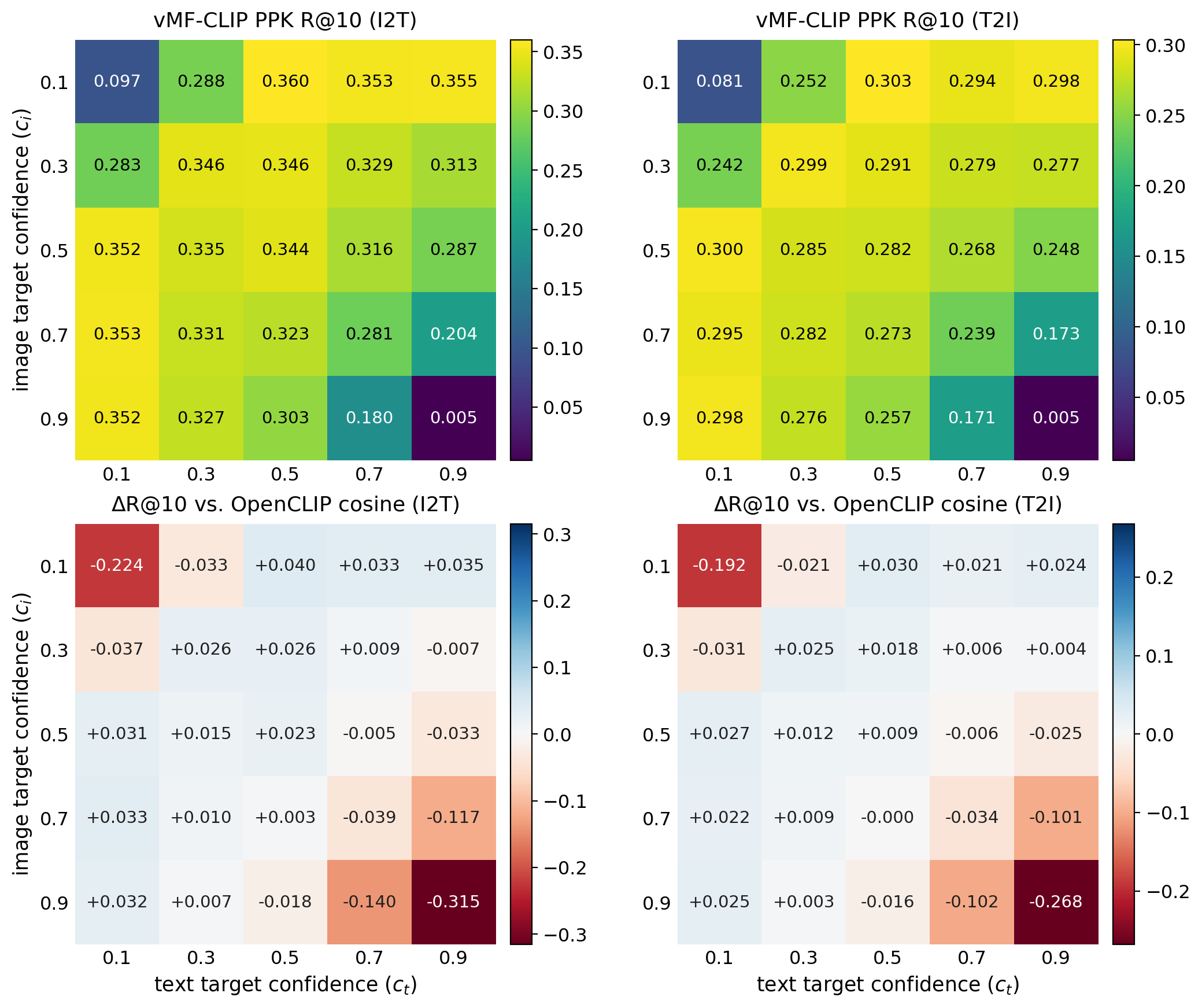}
\caption{
Sweeping the target-confidence operating points $(c_i, c_t)$.
Top: vMF-CLIP PPK R@10 (I2T, T2I), averaged over COCO, Flickr30k, and WIT-EN.
Bottom: difference from the OpenCLIP cosine baseline.
}
\label{fig:app_c0_heatmap}
\end{figure*}

The operating point $c_0=0.3$ was selected in early preliminary experiments (single training runs compared across symmetric operating points) and then held fixed for all experiments reported in the main paper.
The sweep presented here was conducted afterward, as a sensitivity analysis of that choice, and played no role in selecting it.
We sweep the image-side and text-side operating points $(c_i, c_t)$ independently over $\{0.1,0.3,0.5,0.7,0.9\}$ and report vMF-CLIP PPK retrieval and its difference from the OpenCLIP cosine baseline (Figure~\ref{fig:app_c0_heatmap}).
Performance is stable over a broad plateau of moderate operating points and degrades only when both confidences are pushed to extremes; $c_i=c_t=0.3$ lies well inside the plateau.
The sweep is a separate exploratory run with its own training and its own OpenCLIP baseline; absolute R@10 values are therefore not directly comparable to Table~\ref{tab:retrieval_all} of the main paper, and the sweep should be read for its qualitative shape---the plateau and the two failure corners---rather than for exact magnitudes.
The sweep uses the same held-out-CC3M mean-norm calibration as the main-paper experiments, with a per-checkpoint reference mean since each cell is its own training run; the calibration choice is immaterial at this resolution (switching to per-evaluation-set means shifts PPK R@10 by less than $0.002$, the retrieval counterpart of the calibration-robustness check reported in the main paper).
Its own OpenCLIP baseline converges to the same trained temperature as the main paper's (trained logit scale $\exp\approx45.2$, versus $\gamma=45.1$ for the main baseline, Appendix~\ref{app:secF}, well within seed-to-seed variation), which is why $\gamma=45.1$ is used as the reference temperature throughout this section.

\subsection{Why Only the Symmetric Extremes Fail}
\label{app:c0_regimes}

Recall the implemented pair sensitivity (Eq.~\eqref{eq:app_implemented_eta}), $\eta_{ij}=\kappa_i^{\mathrm{img}}\kappa_j^{\mathrm{txt}}/(\alpha+\sqrt{\alpha^2+\rho_{ij}^2})$.
Its denominator has two asymptotic regimes: for $\rho_{ij}\ll d$ (so $\alpha+\sqrt{\alpha^2+\rho_{ij}^2}\approx2\alpha\approx d$), $\eta_{ij}\approx\kappa_i^{\mathrm{img}}\kappa_j^{\mathrm{txt}}/d$; for $\rho_{ij}\gg d$ (so the denominator $\approx\alpha+\rho_{ij}\approx\rho_{ij}$), $\eta_{ij}\approx\kappa_i^{\mathrm{img}}\kappa_j^{\mathrm{txt}}/\rho_{ij}$, which for $\rho_{ij}\gg\alpha$ makes the fraction largely insensitive to further increases in $\rho_{ij}$---the same saturation behind the cross-modal upper bound of Appendix~\ref{app:secB}.
Under the main paper's norm-to-$\kappa$ mapping ($d=512$), the sweep's five operating points give $\kappa_0\approx52,169,341,702,2421$ for $c_0=0.1,\dots,0.9$: $c_0=0.1$ sits in the low-concentration regime ($\kappa_0\ll d$), $c_0=0.9$ in the high-concentration regime ($\kappa_0\gg d$), and $c_0=0.3$ (the main paper's operating point) is comfortably below $d$ but far from either extreme.
The following mechanistic picture explains why performance only degrades at the two symmetric corners of the sweep.

\paragraph{Both concentrations low ($c_i=c_t=0.1$).}
With $\kappa_i^{\mathrm{img}},\kappa_j^{\mathrm{txt}},\rho_{ij}\ll d$, the implemented PPK score becomes exactly cosine-linear,
$s_{ij}^{\mathrm{PPK}}\approx\frac{\kappa_i^{\mathrm{img}}\kappa_j^{\mathrm{txt}}}{d}\cos\theta_{ij}+\mathrm{const}$, so $\eta_{ij}\approx\kappa_i^{\mathrm{img}}\kappa_j^{\mathrm{txt}}/d$.
At $\kappa_i^{\mathrm{img}}=\kappa_j^{\mathrm{txt}}=\kappa_0\approx52$, this gives $\eta\approx5.0$---about $9\times$ below the baseline's own trained temperature ($\gamma=45.1$, Appendix~\ref{app:secF}).
With such a weak, near-constant inverse temperature, the hard-negative weighting central to contrastive training can no longer discriminate between negatives at different angles, and R@10 collapses to $\approx0.09$ (3-dataset average: I2T $0.097$, T2I $0.081$), well below the $\approx0.32$ at $c_0=0.3$.

\paragraph{Both concentrations high ($c_i=c_t=0.9$).}
Symmetrically, at $\kappa_0\approx2421\gg d$, $\rho_{ij}$ also lands in the high-concentration regime and $\eta_{ij}$ saturates; the inverse temperature at $\cos\theta=1$ reaches $\Phi\approx1149$---about $25\times$ \emph{above} $\gamma=45.1$.
Such a low effective temperature drives the retrieval distribution toward one-hot, the familiar over-sharp-temperature pathology of contrastive learning: the softmax weight on each negative collapses to $0$ for nearly every candidate and to $\approx1$ for whichever (largely noise-selected) one happens to be closest, so gradients are simultaneously vanishing almost everywhere and unstable on the one pair that dominates.
R@10 collapses further, to $\approx0.005$ (near chance).
This failure is optimization-driven rather than numerical: the main paper's closed-form log-normalizer approximation is built specifically to avoid evaluating the exact vMF normalizer's modified Bessel function (Eq.~\eqref{eq:app_exact_vmf_normalizer}) at these scales, and it remains numerically stable throughout this regime, unlike a direct evaluation of $C_d$ via $I_\nu(\kappa)\sim e^\kappa/\sqrt{2\pi\kappa}$, which would overflow double precision at $\rho_{ij}\approx2\kappa_0\approx4843$.

\paragraph{Extreme imbalance ($c_i=0.1,c_t=0.9$ or vice versa).}
Writing $\kappa_{\min}\approx52$, $\kappa_{\max}\approx2421$, $\varepsilon=\kappa_{\min}/\kappa_{\max}\approx0.021$, the pair distance expands as
$\rho_{ij}=\kappa_{\max}\sqrt{1+2\varepsilon\cos\theta_{ij}+\varepsilon^2}\approx\kappa_{\max}+\kappa_{\min}\cos\theta_{ij}$,
with error $O(\kappa_{\min}\varepsilon)\approx1.1$.
Since $\rho_{ij}\approx\kappa_{\max}\gg d$, the candidate-dependent part of the score is again cosine-linear, but now with slope pinned to the \emph{weaker} side: $s_{ij}^{\mathrm{PPK}}\approx\mathrm{const}+\kappa_{\min}\cos\theta_{ij}$, saturating the upper bound $\eta_{ij}\le\min(\kappa_i^{\mathrm{img}},\kappa_j^{\mathrm{txt}})$ already established above (Eq.~\eqref{eq:app_implemented_bound}).
The corresponding inverse temperature at $\cos\theta=1$, $\Phi=\frac{\kappa_{\min}\kappa_{\max}}{\kappa_{\min}+\kappa_{\max}}\cdot\frac{\kappa_{\min}+\kappa_{\max}}{\alpha+\sqrt{\alpha^2+(\kappa_{\min}+\kappa_{\max})^2}}\approx45.7$, lands almost exactly on the baseline's own trained $\gamma=45.1$: a temperature neither too flat (previous paragraph) nor too sharp (this one).
Because the slope is pinned near $\kappa_{\min}$ regardless of the candidate's own concentration, and the high-concentration side's contribution is already saturated so it adds little differential bias across candidates, ranking stays close to a pure cosine ordering at a healthy temperature.
R@10 for the two imbalanced corners averages $\approx0.33$ (I2T $0.355/0.352$, T2I $0.298/0.298$), matching the plateau and slightly exceeding the $c_0=0.3$ reference point ($\approx0.32$)---not literally the single best cell in the grid (that is $(c_i,c_t)=(0.1,0.5)$, $\approx0.33$), but well inside the healthy region, in sharp contrast to the two symmetric extremes.
The trade-off is that the low-concentration side's own norm carries little differential information in this regime---the mapping's gain $c_0(1-c_0)/\bar n$ is smaller at $c_0=0.1$ than at moderate $c_0$, and the norm-to-$\kappa$ mapping itself has a flatter slope near $c=0.1$ than near $c=0.5$--$0.9$---so that modality's confidence signal is essentially sacrificed for retrieval accuracy in this operating region.

\paragraph{Why $c_0=0.3$?}
The same quantity also provides a post-hoc explanation of why the operating point selected in the preliminary experiments works as well as it does.
At the symmetric point $\kappa_i^{\mathrm{img}}=\kappa_j^{\mathrm{txt}}=\kappa_0\approx169$ ($c_0=0.3$), $\Phi\approx42.0$---only $7\%$ below $\gamma=45.1$, closer to the baseline's own trained temperature than even the healthy imbalanced corner above.
Across the symmetric diagonal $c_i=c_t\in\{0.1,0.3,0.5,0.7,0.9\}$, $\Phi/\gamma$ grows monotonically ($0.11\times$, $0.93\times$, $2.6\times$, $6.5\times$, $25\times$) while R@10 tracks it almost exactly ($0.09$, $0.32$, $0.31$, $0.26$, $0.005$), peaking at $c_0=0.3$ and degrading gradually as $\Phi$ overshoots $\gamma$ before the sharp collapse at $c_0=0.9$.
In hindsight, the choice of $c_0=0.3$ is therefore not arbitrary: among the symmetric operating points, it is the one whose induced inverse temperature most closely matches the temperature standard contrastive training converges to on its own.
This relationship is not limited to the diagonal: across all $25$ cells of the sweep, the log-distance from the baseline's own temperature, $|\log(\Phi/\gamma)|$, correlates with R@10 at Pearson $r=-0.86$---whether a cell is symmetric or imbalanced, the closer its induced temperature sits to $\gamma$, the higher its retrieval performance.

Table~\ref{tab:app_c0_regimes} summarizes the three regimes.

\begin{table}[h]
\centering
\small
\caption{
Summary of the three regimes in the $c_i\times c_t$ sweep (3-dataset average R@10, vMF-CLIP PPK).
Inverse temperature is $\eta$ or $\Phi$ (Eq.~\eqref{eq:app_implemented_eta}) at $\cos\theta=1$; the baseline's own trained temperature is $\gamma=45.1$ (Appendix~\ref{app:secF}).
}
\label{tab:app_c0_regimes}
\setlength{\tabcolsep}{4pt}
\begin{tabular}{@{}lccc@{}}
\toprule
& Both low & Both high & Imbalanced \\
& $(0.1,0.1)$ & $(0.9,0.9)$ & $(0.1,0.9)$ \\
\midrule
Score form & cosine, slope $\kappa_i\kappa_j/d$ & saturating & cosine, slope $\kappa_{\min}$ \\
Inverse temp.\ & $\approx5.0$ & $\approx1149$ & $\approx45.7$ \\
vs.\ $\gamma=45.1$ & $9\times$ below & $25\times$ above & matches \\
R@10 & $\approx0.09$ & $\approx0.005$ & $\approx0.33$ \\
\bottomrule
\end{tabular}
\end{table}

\section{E. Results Per Datasets}
\refstepcounter{appsec}\label{app:secE}

Tables~\ref{tab:retrieval_all} and~\ref{tab:pair_verification} in the main paper report averages over COCO,
Flickr30k, and WIT-EN.  For completeness, we report the corresponding
per-dataset results, breaking the retrieval results out at
R@1, R@5, and R@10 (Tables~\ref{tab:app_retrieval_per_dataset_r1}--\ref{tab:app_retrieval_per_dataset}) and the verification results (Table~\ref{tab:app_pair_verification_per_dataset}).  All entries are the mean $\pm$ standard
deviation over the same three training seeds used in the main paper.

\paragraph{Construction of the WIT-EN pool.}
The WIT-EN evaluation set is built from the official WIT v1 test TSVs:
we keep English rows with a non-empty reference description and group
rows by image URL, so that multiple reference descriptions of the same
image become multiple positive captions.  Images are fetched as
500-pixel-wide Wikimedia thumbnails (falling back to the original
upload when no thumbnail is available) and saved with the longest side
capped at 512 pixels.  Exact byte-level
duplicates are removed; near-duplicates---both within the candidate set
and against COCO val2017 and the Flickr30k test split---are detected
with a difference hash (dHash, Hamming distance $\leq 4$) and either
merged (internal) or dropped (overlap with the other evaluation sets).
The first 5{,}000 surviving images in MD5(image URL) order form the
retrieval pool (6{,}865 captions).  The exact 5{,}000-image pool is
identified by the metadata TSV included in the Code and Data
Supplement, whose build script regenerates the pool from the public
TSVs.

\begin{table*}[h]
\centering
\footnotesize
\caption{
Per-dataset breakdown of the R@1 retrieval results, using the same
encoders, scores, and three training seeds as Table~\ref{tab:retrieval_all} of the main
paper.  Bold marks the best encoder--score combination in each
dataset--direction column, determined before rounding.
}
\label{tab:app_retrieval_per_dataset_r1}
\setlength{\tabcolsep}{2.5pt}
\begin{tabular}{@{}llcccccc@{}}
\toprule
& & \multicolumn{2}{c}{COCO}
& \multicolumn{2}{c}{Flickr30k}
& \multicolumn{2}{c}{WIT-EN} \\
\cmidrule(lr){3-4}\cmidrule(lr){5-6}\cmidrule(l){7-8}
Encoder & Score
& I2T & T2I
& I2T & T2I
& I2T & T2I \\
\midrule
OpenCLIP & Cosine
& 0.0923{\scriptsize$\pm$0.0047} & 0.0739{\scriptsize$\pm$0.0015}
& 0.2000{\scriptsize$\pm$0.0010} & 0.1419{\scriptsize$\pm$0.0035}
& 0.0181{\scriptsize$\pm$0.0001} & 0.0152{\scriptsize$\pm$0.0011} \\
OpenCLIP & PPK
& 0.0889{\scriptsize$\pm$0.0020} & 0.0724{\scriptsize$\pm$0.0004}
& 0.1983{\scriptsize$\pm$0.0055} & 0.1474{\scriptsize$\pm$0.0050}
& \textbf{0.0205}{\scriptsize$\pm$0.0009} & 0.0164{\scriptsize$\pm$0.0007} \\
vMF-CLIP & Cosine
& 0.0759{\scriptsize$\pm$0.0031} & 0.0746{\scriptsize$\pm$0.0016}
& 0.1783{\scriptsize$\pm$0.0146} & 0.1505{\scriptsize$\pm$0.0041}
& 0.0122{\scriptsize$\pm$0.0014} & 0.0154{\scriptsize$\pm$0.0016} \\
vMF-CLIP & PPK
& \textbf{0.1028}{\scriptsize$\pm$0.0033} & \textbf{0.0812}{\scriptsize$\pm$0.0015}
& \textbf{0.2157}{\scriptsize$\pm$0.0081} & \textbf{0.1599}{\scriptsize$\pm$0.0040}
& 0.0204{\scriptsize$\pm$0.0011} & \textbf{0.0173}{\scriptsize$\pm$0.0019} \\
vMF-CLIP & +shuf.\ $\kappa$
& 0.0731{\scriptsize$\pm$0.0040} & 0.0686{\scriptsize$\pm$0.0029}
& 0.1750{\scriptsize$\pm$0.0108} & 0.1452{\scriptsize$\pm$0.0062}
& 0.0101{\scriptsize$\pm$0.0012} & 0.0149{\scriptsize$\pm$0.0016} \\
vMF-CLIP & +const.\ $\kappa$
& 0.0759{\scriptsize$\pm$0.0031} & 0.0746{\scriptsize$\pm$0.0016}
& 0.1783{\scriptsize$\pm$0.0146} & 0.1505{\scriptsize$\pm$0.0041}
& 0.0122{\scriptsize$\pm$0.0014} & 0.0154{\scriptsize$\pm$0.0016} \\
\bottomrule
\end{tabular}
\end{table*}

\begin{table*}[h]
\centering
\footnotesize
\caption{
Per-dataset breakdown of the R@5 retrieval results, using the same
encoders, scores, and three training seeds as Table~\ref{tab:retrieval_all} of the main
paper.  Bold marks the best encoder--score combination in each
dataset--direction column, determined before rounding.
}
\label{tab:app_retrieval_per_dataset_r5}
\setlength{\tabcolsep}{2.5pt}
\begin{tabular}{@{}llcccccc@{}}
\toprule
& & \multicolumn{2}{c}{COCO}
& \multicolumn{2}{c}{Flickr30k}
& \multicolumn{2}{c}{WIT-EN} \\
\cmidrule(lr){3-4}\cmidrule(lr){5-6}\cmidrule(l){7-8}
Encoder & Score
& I2T & T2I
& I2T & T2I
& I2T & T2I \\
\midrule
OpenCLIP & Cosine
& 0.2461{\scriptsize$\pm$0.0030} & 0.2037{\scriptsize$\pm$0.0027}
& 0.4217{\scriptsize$\pm$0.0060} & 0.3536{\scriptsize$\pm$0.0038}
& 0.0486{\scriptsize$\pm$0.0019} & 0.0479{\scriptsize$\pm$0.0020} \\
OpenCLIP & PPK
& 0.2333{\scriptsize$\pm$0.0078} & 0.2028{\scriptsize$\pm$0.0035}
& 0.4167{\scriptsize$\pm$0.0090} & 0.3563{\scriptsize$\pm$0.0081}
& 0.0489{\scriptsize$\pm$0.0005} & 0.0475{\scriptsize$\pm$0.0016} \\
vMF-CLIP & Cosine
& 0.2210{\scriptsize$\pm$0.0096} & 0.2113{\scriptsize$\pm$0.0023}
& 0.4313{\scriptsize$\pm$0.0045} & 0.3699{\scriptsize$\pm$0.0090}
& 0.0399{\scriptsize$\pm$0.0012} & 0.0474{\scriptsize$\pm$0.0023} \\
vMF-CLIP & PPK
& \textbf{0.2707}{\scriptsize$\pm$0.0043} & \textbf{0.2219}{\scriptsize$\pm$0.0025}
& \textbf{0.4617}{\scriptsize$\pm$0.0087} & \textbf{0.3787}{\scriptsize$\pm$0.0033}
& \textbf{0.0537}{\scriptsize$\pm$0.0006} & \textbf{0.0489}{\scriptsize$\pm$0.0026} \\
vMF-CLIP & +shuf.\ $\kappa$
& 0.2129{\scriptsize$\pm$0.0051} & 0.2024{\scriptsize$\pm$0.0036}
& 0.4230{\scriptsize$\pm$0.0131} & 0.3616{\scriptsize$\pm$0.0063}
& 0.0364{\scriptsize$\pm$0.0024} & 0.0465{\scriptsize$\pm$0.0024} \\
vMF-CLIP & +const.\ $\kappa$
& 0.2210{\scriptsize$\pm$0.0096} & 0.2113{\scriptsize$\pm$0.0023}
& 0.4313{\scriptsize$\pm$0.0045} & 0.3699{\scriptsize$\pm$0.0090}
& 0.0399{\scriptsize$\pm$0.0012} & 0.0474{\scriptsize$\pm$0.0023} \\
\bottomrule
\end{tabular}
\end{table*}

\begin{table*}[h]
\centering
\footnotesize
\caption{
Per-dataset breakdown of the R@10 retrieval results, using the same
encoders, scores, and three training seeds as Table~\ref{tab:retrieval_all} of the main
paper.  Bold marks the best encoder--score combination in each
dataset--direction column, determined before rounding.
}
\label{tab:app_retrieval_per_dataset}
\setlength{\tabcolsep}{2.5pt}
\begin{tabular}{@{}llcccccc@{}}
\toprule
& & \multicolumn{2}{c}{COCO}
& \multicolumn{2}{c}{Flickr30k}
& \multicolumn{2}{c}{WIT-EN} \\
\cmidrule(lr){3-4}\cmidrule(lr){5-6}\cmidrule(l){7-8}
Encoder & Score
& I2T & T2I
& I2T & T2I
& I2T & T2I \\
\midrule
OpenCLIP & Cosine
& 0.3467{\scriptsize$\pm$0.0029} & 0.2955{\scriptsize$\pm$0.0033}
& 0.5410{\scriptsize$\pm$0.0044} & 0.4616{\scriptsize$\pm$0.0068}
& 0.0730{\scriptsize$\pm$0.0012} & 0.0740{\scriptsize$\pm$0.0011} \\
OpenCLIP & PPK
& 0.3307{\scriptsize$\pm$0.0013} & 0.2950{\scriptsize$\pm$0.0045}
& 0.5357{\scriptsize$\pm$0.0031} & 0.4655{\scriptsize$\pm$0.0084}
& 0.0691{\scriptsize$\pm$0.0038} & 0.0734{\scriptsize$\pm$0.0006} \\
vMF-CLIP & Cosine
& 0.3249{\scriptsize$\pm$0.0088} & 0.3058{\scriptsize$\pm$0.0035}
& 0.5500{\scriptsize$\pm$0.0223} & 0.4875{\scriptsize$\pm$0.0049}
& 0.0620{\scriptsize$\pm$0.0035} & 0.0739{\scriptsize$\pm$0.0028} \\
vMF-CLIP & PPK
& \textbf{0.3727}{\scriptsize$\pm$0.0054} & \textbf{0.3157}{\scriptsize$\pm$0.0039}
& \textbf{0.5730}{\scriptsize$\pm$0.0113} & \textbf{0.4932}{\scriptsize$\pm$0.0013}
& \textbf{0.0811}{\scriptsize$\pm$0.0037} & \textbf{0.0767}{\scriptsize$\pm$0.0020} \\
vMF-CLIP & +shuf.\ $\kappa$
& 0.3147{\scriptsize$\pm$0.0045} & 0.2970{\scriptsize$\pm$0.0029}
& 0.5473{\scriptsize$\pm$0.0142} & 0.4815{\scriptsize$\pm$0.0058}
& 0.0572{\scriptsize$\pm$0.0022} & 0.0706{\scriptsize$\pm$0.0021} \\
vMF-CLIP & +const.\ $\kappa$
& 0.3249{\scriptsize$\pm$0.0088} & 0.3058{\scriptsize$\pm$0.0035}
& 0.5500{\scriptsize$\pm$0.0223} & 0.4875{\scriptsize$\pm$0.0049}
& 0.0620{\scriptsize$\pm$0.0035} & 0.0739{\scriptsize$\pm$0.0028} \\
\bottomrule
\end{tabular}
\end{table*}

\begin{table*}[h]
\centering
\scriptsize
\caption{
Per-dataset breakdown of the top-1 match-verification AUROC results
summarized in Table~\ref{tab:pair_verification} of the main paper, grouped by encoder and
retrieval rule as there.  The first three blocks and the top-1
similarity row reuse the single forward pass already performed for
retrieval; the MC Dropout and adversarial-stability rows need the
extra computation noted in parentheses.  Bold
marks the best result within each block and dataset--direction column,
determined before rounding.
}
\label{tab:app_pair_verification_per_dataset}
\setlength{\tabcolsep}{2.0pt}
\begin{tabular}{@{}lcccccc@{}}
\toprule
& \multicolumn{2}{c}{COCO}
& \multicolumn{2}{c}{Flickr30k}
& \multicolumn{2}{c}{WIT-EN} \\
\cmidrule(lr){2-3}\cmidrule(lr){4-5}\cmidrule(l){6-7}
Signal
& I2T & T2I
& I2T & T2I
& I2T & T2I \\
\midrule
\multicolumn{7}{@{}l}{\emph{OpenCLIP: cosine retrieval}} \\
Cosine margin
& 0.567{\scriptsize$\pm$0.008} & 0.636{\scriptsize$\pm$0.001}
& 0.559{\scriptsize$\pm$0.011} & 0.649{\scriptsize$\pm$0.010}
& 0.608{\scriptsize$\pm$0.031} & 0.646{\scriptsize$\pm$0.007} \\
Entropy
& \textbf{0.705}{\scriptsize$\pm$0.010} & \textbf{0.710}{\scriptsize$\pm$0.010}
& \textbf{0.702}{\scriptsize$\pm$0.017} & \textbf{0.721}{\scriptsize$\pm$0.003}
& \textbf{0.706}{\scriptsize$\pm$0.024} & 0.767{\scriptsize$\pm$0.001} \\
Pair $\eta$
& 0.538{\scriptsize$\pm$0.006} & 0.545{\scriptsize$\pm$0.001}
& 0.620{\scriptsize$\pm$0.026} & 0.616{\scriptsize$\pm$0.007}
& 0.660{\scriptsize$\pm$0.028} & \textbf{0.773}{\scriptsize$\pm$0.019} \\
\midrule
\multicolumn{7}{@{}l}{\emph{vMF-CLIP: cosine retrieval}} \\
Cosine margin
& 0.552{\scriptsize$\pm$0.009} & \textbf{0.622}{\scriptsize$\pm$0.004}
& 0.582{\scriptsize$\pm$0.012} & 0.649{\scriptsize$\pm$0.002}
& 0.603{\scriptsize$\pm$0.002} & 0.637{\scriptsize$\pm$0.039} \\
Entropy
& 0.479{\scriptsize$\pm$0.008} & 0.490{\scriptsize$\pm$0.014}
& 0.633{\scriptsize$\pm$0.027} & \textbf{0.668}{\scriptsize$\pm$0.019}
& 0.586{\scriptsize$\pm$0.044} & 0.751{\scriptsize$\pm$0.019} \\
Pair $\eta$
& \textbf{0.695}{\scriptsize$\pm$0.015} & 0.615{\scriptsize$\pm$0.004}
& \textbf{0.666}{\scriptsize$\pm$0.007} & 0.603{\scriptsize$\pm$0.008}
& \textbf{0.730}{\scriptsize$\pm$0.023} & \textbf{0.762}{\scriptsize$\pm$0.012} \\
\midrule
\multicolumn{7}{@{}l}{\emph{vMF-CLIP: native PPK retrieval}} \\
PPK margin
& 0.585{\scriptsize$\pm$0.018} & 0.634{\scriptsize$\pm$0.004}
& 0.595{\scriptsize$\pm$0.032} & 0.655{\scriptsize$\pm$0.008}
& 0.623{\scriptsize$\pm$0.003} & 0.666{\scriptsize$\pm$0.017} \\
PPK entropy
& \textbf{0.718}{\scriptsize$\pm$0.007} & \textbf{0.707}{\scriptsize$\pm$0.003}
& \textbf{0.711}{\scriptsize$\pm$0.032} & \textbf{0.721}{\scriptsize$\pm$0.002}
& \textbf{0.713}{\scriptsize$\pm$0.009} & \textbf{0.830}{\scriptsize$\pm$0.016} \\
Pair $\eta$
& 0.602{\scriptsize$\pm$0.018} & 0.565{\scriptsize$\pm$0.005}
& 0.594{\scriptsize$\pm$0.016} & 0.573{\scriptsize$\pm$0.012}
& 0.627{\scriptsize$\pm$0.030} & 0.733{\scriptsize$\pm$0.007} \\
\midrule
\multicolumn{7}{@{}l}{\emph{OpenCLIP: dedicated uncertainty estimators}} \\
Top-1 similarity
& 0.569{\scriptsize$\pm$0.010} & 0.548{\scriptsize$\pm$0.009}
& 0.609{\scriptsize$\pm$0.011} & 0.619{\scriptsize$\pm$0.007}
& 0.656{\scriptsize$\pm$0.010} & 0.711{\scriptsize$\pm$0.013} \\
MC Dropout (50 passes)
& \textbf{0.698}{\scriptsize$\pm$0.009} & \textbf{0.674}{\scriptsize$\pm$0.014}
& \textbf{0.689}{\scriptsize$\pm$0.022} & \textbf{0.706}{\scriptsize$\pm$0.010}
& \textbf{0.752}{\scriptsize$\pm$0.031} & \textbf{0.779}{\scriptsize$\pm$0.021} \\
Adv.\ stability (score grad.)
& 0.578{\scriptsize$\pm$0.007} & 0.631{\scriptsize$\pm$0.001}
& 0.591{\scriptsize$\pm$0.012} & 0.655{\scriptsize$\pm$0.010}
& 0.614{\scriptsize$\pm$0.027} & 0.660{\scriptsize$\pm$0.008} \\
\bottomrule
\end{tabular}
\end{table*}

\FloatBarrier
\subsection{Statistical Significance of Retrieval Gains}

Table~\ref{tab:retrieval_all} of the main paper reports seed means.
Here we test the differences at the query level (Table~\ref{tab:app_significance}).
For each dataset and direction we average each query's hit indicator over the three seeds and resample queries 2{,}000 times (paired bootstrap); the intervals therefore capture query sampling but not seed variation, which we report separately as the number of seeds in which the difference is positive.

\begin{table}[h]
\centering
\small
\setlength{\tabcolsep}{4pt}
\begin{tabular}{@{}ll@{\hspace{2em}}c@{\hspace{2em}}c@{\hspace{2em}}c@{}}
\toprule
Dataset & Dir. & $\Delta$R@1 & $\Delta$R@5 & $\Delta$R@10 \\
\midrule
\multicolumn{5}{@{}l}{\emph{vMF-CLIP PPK $-$ OpenCLIP cosine}} \\
COCO & I2T & $+$.011 [\phantom{$-$}.005, \phantom{$-$}.016] (3/3) & $+$.025 [\phantom{$-$}.017, \phantom{$-$}.033] (3/3) & $+$.026 [\phantom{$-$}.018, \phantom{$-$}.035] (3/3) \\
COCO & T2I & $+$.007 [\phantom{$-$}.005, \phantom{$-$}.010] (3/3) & $+$.018 [\phantom{$-$}.015, \phantom{$-$}.021] (3/3) & $+$.020 [\phantom{$-$}.017, \phantom{$-$}.024] (3/3) \\
Flickr30k & I2T & $+$.016 [\phantom{$-$}.001, \phantom{$-$}.032] (3/3) & $+$.040 [\phantom{$-$}.021, \phantom{$-$}.059] (3/3) & $+$.032 [\phantom{$-$}.013, \phantom{$-$}.050] (3/3) \\
Flickr30k & T2I & $+$.018 [\phantom{$-$}.012, \phantom{$-$}.025] (3/3) & $+$.025 [\phantom{$-$}.018, \phantom{$-$}.033] (3/3) & $+$.032 [\phantom{$-$}.023, \phantom{$-$}.040] (3/3) \\
WIT-EN & I2T & $+$.002 [$-$.000, \phantom{$-$}.005] (3/3) & $+$.005 [\phantom{$-$}.002, \phantom{$-$}.009] (3/3) & $+$.008 [\phantom{$-$}.004, \phantom{$-$}.013] (3/3) \\
WIT-EN & T2I & $+$.002 [$-$.000, \phantom{$-$}.004] (3/3) & $+$.001 [$-$.002, \phantom{$-$}.004] (1/3) & $+$.003 [$-$.002, \phantom{$-$}.007] (2/3) \\
\midrule
\multicolumn{5}{@{}l}{\emph{vMF-CLIP cosine $-$ OpenCLIP cosine (direction preservation)}} \\
COCO & I2T & $-$.016 [$-$.022, $-$.011] (0/3) & $-$.025 [$-$.033, $-$.018] (0/3) & $-$.022 [$-$.030, $-$.014] (0/3) \\
COCO & T2I & $+$.001 [$-$.002, \phantom{$-$}.003] (3/3) & $+$.008 [\phantom{$-$}.004, \phantom{$-$}.011] (3/3) & $+$.010 [\phantom{$-$}.007, \phantom{$-$}.014] (3/3) \\
Flickr30k & I2T & $-$.022 [$-$.038, $-$.005] (0/3) & $+$.010 [$-$.009, \phantom{$-$}.029] (2/3) & $+$.009 [$-$.011, \phantom{$-$}.028] (2/3) \\
Flickr30k & T2I & $+$.009 [\phantom{$-$}.002, \phantom{$-$}.015] (3/3) & $+$.016 [\phantom{$-$}.009, \phantom{$-$}.024] (3/3) & $+$.026 [\phantom{$-$}.018, \phantom{$-$}.034] (3/3) \\
WIT-EN & I2T & $-$.006 [$-$.008, $-$.003] (0/3) & $-$.009 [$-$.012, $-$.005] (0/3) & $-$.011 [$-$.016, $-$.007] (0/3) \\
WIT-EN & T2I & $+$.000 [$-$.002, \phantom{$-$}.002] (1/3) & $-$.000 [$-$.004, \phantom{$-$}.003] (1/3) & $-$.000 [$-$.004, \phantom{$-$}.004] (1/3) \\
\bottomrule
\end{tabular}
\caption{
Query-level paired-bootstrap differences in recall: point estimate, 95\% interval, and (in parentheses) the number of seeds with a positive difference.
}
\label{tab:app_significance}
\end{table}

The gain of vMF-CLIP with PPK over the OpenCLIP cosine baseline is significant in every COCO and Flickr30k cell and for WIT-EN I2T at R@5 and R@10; WIT-EN T2I shows no significant difference.
The cosine comparison quantifies the direction-preservation statement of the main paper: vMF-CLIP's directions are significantly weaker for I2T (e.g., COCO R@10 $-0.022$, in all seeds) and equal or stronger for T2I.

\FloatBarrier
\section{F. Temperature Degrees of Freedom during Training}
\refstepcounter{appsec}\label{app:secF}

\begin{figure}[h]
\centering
\includegraphics[keepaspectratio, width=0.6\columnwidth]
{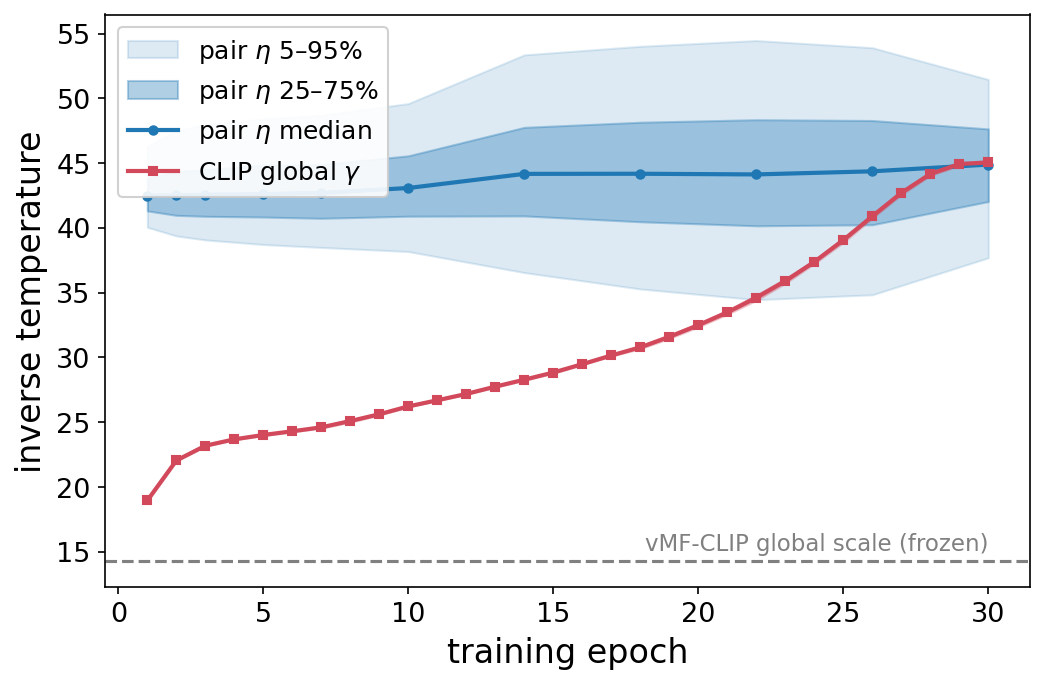}
\caption{
Temperature degrees of freedom during training (CC3M, ViT-B/32, $c_0=0.3$; 3 seeds).
Standard CLIP's only temperature degree of freedom is its global logit scale $\gamma$, which grows from $19.0$ to $45.1$ over 30 epochs.
vMF-CLIP's global logit scale is unused by the PPK objective and stays frozen (dashed line), while the reused norms carry a distribution of pair-specific inverse temperatures $\eta$ (median with 25--75\% and 5--95\% bands over 1,000 held-out CC3M pairs at their realized angles).
}
\label{fig:app_temp_evolution}
\end{figure}

\begin{figure}[h]
\centering
\includegraphics[width=\textwidth]{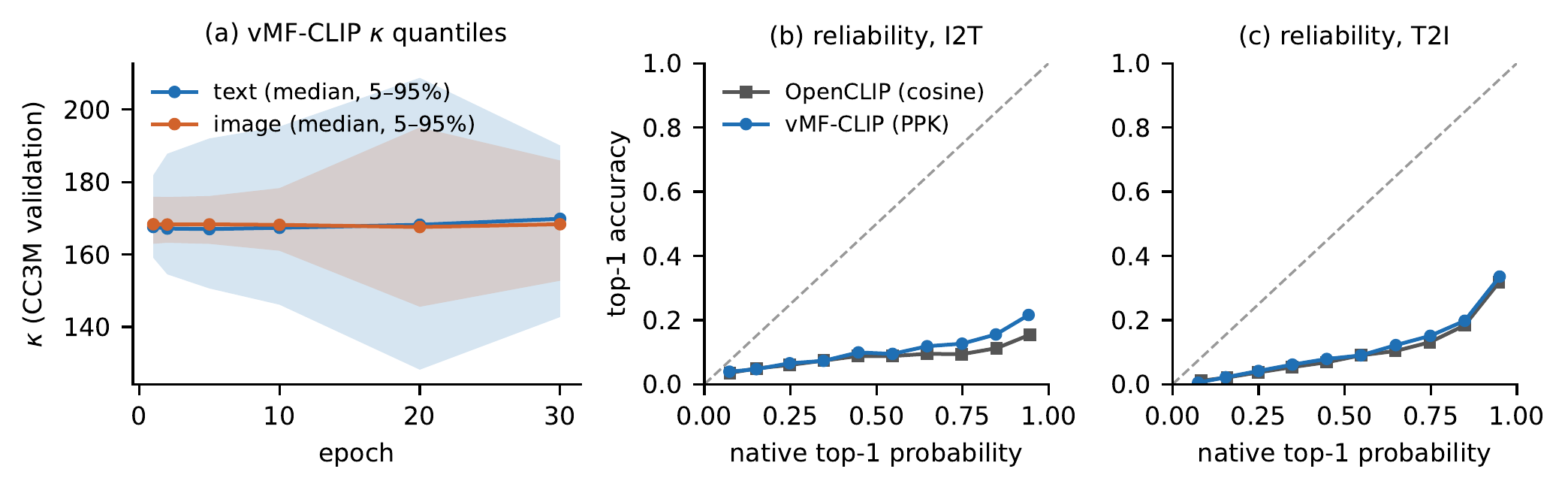}
\caption{
(a) Median and 5--95\% range of vMF-CLIP concentrations per epoch on 12{,}000 held-out CC3M pairs (three seeds).
(b, c) 10-bin reliability diagrams of the native top-1 probability for OpenCLIP (cosine retrieval) and vMF-CLIP (PPK retrieval), pooled over the three datasets and seeds (bins with fewer than 30 queries omitted).
}
\label{fig:app_dynamics}
\end{figure}

Figure~\ref{fig:app_temp_evolution} traces the temperature degrees of freedom of both models during training.
The baseline adapts a single global $\gamma$; vMF-CLIP instead maintains a distribution of pair-specific inverse temperatures whose instance-wise spread more than doubles over training (5--95\% width $6.2\!\to\!13.8$), while its unused global scale stays at initialization.
Because the $c_0$ calibration pins the median of this distribution near a fixed operating point, what training shapes is the per-instance allocation of temperature rather than its overall scale (the concentrations' 5--95\% range itself widens only modestly; Figure~\ref{fig:app_dynamics}(a)).
Notably, Appendix~\ref{app:secD} shows that the $c_0=0.3$ operating point used throughout lies well inside the sweep's broad plateau (though not at its optimum), and that its induced inverse temperature closely matches the temperature the baseline learns for itself.

\FloatBarrier
\subsection{Training Dynamics by Concentration}

Eq.~\eqref{eq:directional_gradient} scales each pair's gradient by its inverse temperature, so low-concentration samples could be under-trained.
On held-out CC3M pairs (batches of 128, as in training), the lowest text-concentration quintile receives an inverse temperature about 10--20\% smaller than the highest.
To test whether these samples learn more slowly than they would under the CLIP objective, we fix the quintiles by vMF-CLIP's epoch-1 concentration and track the same samples in both models (Table~\ref{tab:app_dynamics}).

\begin{table}[h]
\centering
\small
\setlength{\tabcolsep}{6pt}
\begin{tabular}{@{}llcccc@{}}
\toprule
& & \multicolumn{2}{c}{Lowest quintile} & \multicolumn{2}{c}{Highest quintile} \\
\cmidrule(lr){3-4}\cmidrule(l){5-6}
Query & Model & epoch 1 & epoch 30 & epoch 1 & epoch 30 \\
\midrule
text & vMF-CLIP & 0.106 & 0.380 & 0.369 & 0.784 \\
text & OpenCLIP & 0.095 & 0.367 & 0.354 & 0.768 \\
image & vMF-CLIP & 0.117 & 0.447 & 0.322 & 0.640 \\
image & OpenCLIP & 0.112 & 0.433 & 0.301 & 0.615 \\
\bottomrule
\end{tabular}
\caption{
In-batch top-1 accuracy of fixed sample groups (quintiles of vMF-CLIP's epoch-1 concentration), mean over three seeds.
}
\label{tab:app_dynamics}
\end{table}

Low-concentration samples are harder for both models and improve at the same pace in both; vMF-CLIP is slightly ahead in every group.
Their slower progress therefore reflects intrinsic difficulty, not under-fitting caused by the PPK objective.

\FloatBarrier
\section{G. A Norm-as-Temperature Baseline}
\refstepcounter{appsec}\label{app:secG}

Appendix~\ref{app:secF} shows that what vMF-CLIP's training shapes is the per-pair allocation of temperature.
A natural minimal alternative is therefore to grant standard CLIP exactly that degree of freedom and nothing else: reuse the pre-normalization norms as a pair-specific temperature on the cosine logit, with no vMF distributions and no PPK normalizer.
This section trains that baseline (\emph{NormTemp}) under the main paper's protocol and shows that, under a matched training budget and calibration, it does not account for vMF-CLIP's gains.

\paragraph{Score.}
NormTemp replaces the CLIP logit $\gamma\cos\theta_{ij}$ by
\begin{equation}
s_{ij}
=
\gamma\,
\frac{c_i}{c_0}\,
\frac{c_j}{c_0}\,
\cos\theta_{ij},
\label{eq:app_normtemp}
\end{equation}
where $c_i$ and $c_j$ are obtained from each feature's pre-normalization norm by the same bounded relative-norm mapping used for vMF-CLIP's concentrations (the mapping preceding Eq.~\eqref{eq:kappa_mapping} of the main paper), with the same per-modality EMA calibration and the same operating point $c_0=0.3$.
A feature at the modality-average norm has $c=c_0$, so both factors equal $1$ and Eq.~\eqref{eq:app_normtemp} reduces exactly to the standard CLIP logit (we verified this reduction numerically); unlike vMF-CLIP, whose PPK objective leaves the global scale unused (Appendix~\ref{app:secF}), $\gamma$ retains its usual role and is trained as usual.
The norms thus carry a per-pair inverse temperature, as in vMF-CLIP, but the score remains a scaled cosine: there is no concentration-dependent normalizer and no distributional structure.

\paragraph{Protocol.}
Training is identical to the main setup (CC3M, ViT-B/32, 30 epochs, batch size 128, learning rate $5\times10^{-4}$, three seeds), with Eq.~\eqref{eq:app_normtemp} replacing the logit in the bidirectional contrastive objective.
Evaluation uses the same three benchmarks and pipeline as Table~\ref{tab:retrieval_all} of the main paper, under three retrieval scores: plain cosine, PPK applied post hoc to the frozen NormTemp features (with $\kappa$ reconstructed from its norms via Eq.~\eqref{eq:kappa_mapping}), and the native NormTemp score of Eq.~\eqref{eq:app_normtemp}.

\begin{table}[h]
\centering
\small
\caption{
NormTemp baseline: R@1 and R@10 macro-averaged over COCO, Flickr30k, and WIT-EN (mean$\pm$sd, three seeds).
The OpenCLIP and vMF-CLIP rows repeat the corresponding conditions of Table~\ref{tab:retrieval_all} of the main paper for reference.
Bold marks the best encoder--score combination per column.
}
\label{tab:app_normtemp}
\setlength{\tabcolsep}{2.5pt}
\begin{tabular}{llcccc}
\toprule
& & \multicolumn{2}{c}{I2T} & \multicolumn{2}{c}{T2I} \\
\cmidrule(lr){3-4}\cmidrule(l){5-6}
Encoder & Score & R@1 & R@10 & R@1 & R@10 \\
\midrule
OpenCLIP & Cosine & 0.103{\scriptsize$\pm$0.002} & 0.320{\scriptsize$\pm$0.002} & 0.077{\scriptsize$\pm$0.001} & 0.277{\scriptsize$\pm$0.004} \\
vMF-CLIP & PPK & \textbf{0.113}{\scriptsize$\pm$0.002} & \textbf{0.342}{\scriptsize$\pm$0.004} & \textbf{0.086}{\scriptsize$\pm$0.001} & \textbf{0.295}{\scriptsize$\pm$0.001} \\
NormTemp & Cosine & 0.069{\scriptsize$\pm$0.001} & 0.276{\scriptsize$\pm$0.002} & 0.070{\scriptsize$\pm$0.002} & 0.267{\scriptsize$\pm$0.005} \\
NormTemp & PPK & 0.098{\scriptsize$\pm$0.004} & 0.320{\scriptsize$\pm$0.003} & 0.075{\scriptsize$\pm$0.001} & 0.274{\scriptsize$\pm$0.006} \\
NormTemp & NormTemp & 0.102{\scriptsize$\pm$0.003} & 0.322{\scriptsize$\pm$0.004} & 0.075{\scriptsize$\pm$0.001} & 0.274{\scriptsize$\pm$0.005} \\
\bottomrule
\end{tabular}
\end{table}

\paragraph{Results.}
Table~\ref{tab:app_normtemp} reports the macro-averaged results.
With its native score, NormTemp reaches the level of the OpenCLIP cosine baseline ($0.322$ vs.\ $0.320$ I2T R@10; $0.274$ vs.\ $0.277$ T2I) but stays below vMF-CLIP with PPK on every metric, and the same ordering holds separately on each of the three datasets (I2T R@10: $0.348$ vs.\ $0.373$ on COCO, $0.540$ vs.\ $0.573$ on Flickr30k, $0.077$ vs.\ $0.081$ on WIT-EN); the gaps are an order of magnitude larger than the seed variation.
Two further observations sharpen the reading.
First, cosine retrieval on NormTemp features is clearly degraded relative to OpenCLIP ($0.276$ vs.\ $0.320$ I2T R@10): reallocating temperature across pairs during training distorts the learned directions, and the native score's norm factors only recover---not exceed---what its own cosine loses.
Second, applying PPK post hoc to the frozen NormTemp features performs on par with the native score, so the shortfall is not a property of the evaluation-time scoring rule but of what the objective learns.
Under the same training budget and calibration, pair-specific temperature alone therefore neither improves learning over standard CLIP nor approaches vMF-CLIP's PPK retrieval: the gains of the main paper require the probabilistic structure of the PPK objective, not merely norm-dependent scaling of the cosine score.

\FloatBarrier
\section{H. Additional Verification Analyses}
\refstepcounter{appsec}
\label{app:secH}

\subsection{Incremental Predictive Value of Pair $\eta$ under PPK Retrieval}

\begin{figure*}[h]
\centering
\includegraphics[keepaspectratio, width=\textwidth]
{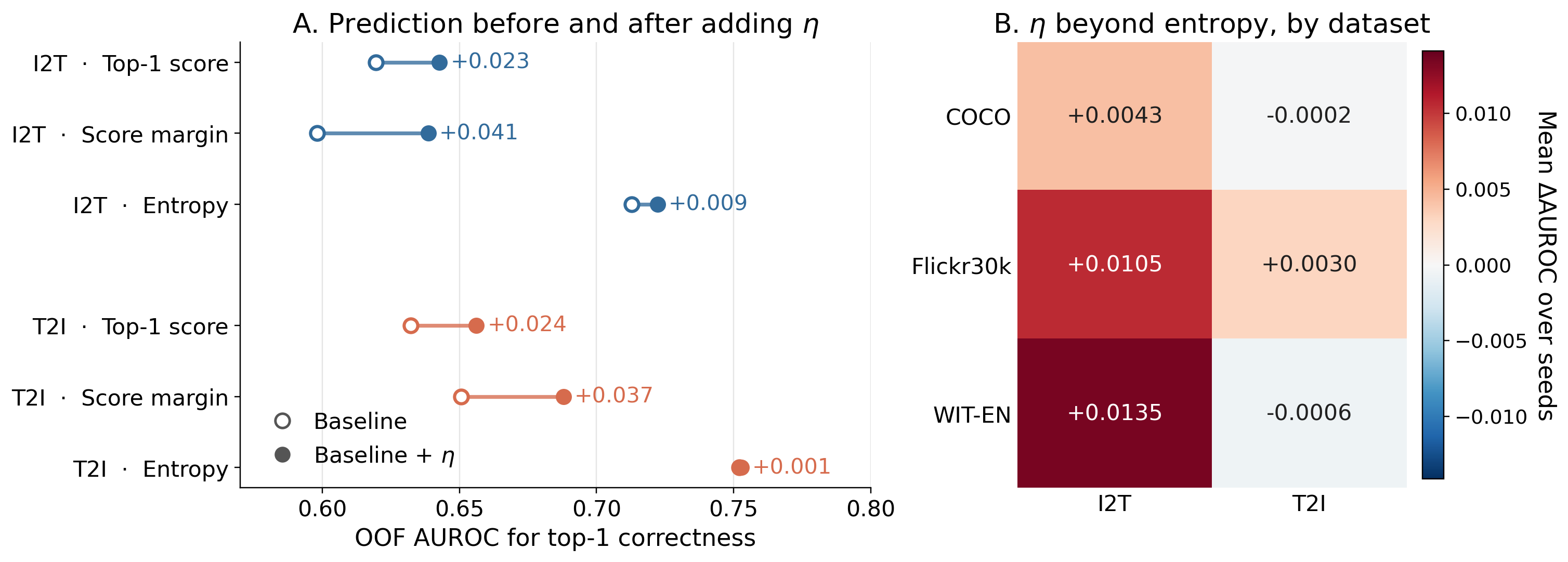}
\caption{
Incremental predictive value of pair $\eta$ under native PPK retrieval (vMF-CLIP).
For each baseline confidence signal (top-1 PPK score, PPK margin, PPK entropy), a 5-fold out-of-fold ridge-logistic probe predicting top-1 correctness is compared with the same probe augmented by pair $\eta$.
(A) Out-of-fold AUROC before (open) and after (filled) adding $\eta$, macro-averaged over COCO, Flickr30k, and WIT-EN and averaged over three seeds; per-condition sign counts are given in the text.
(B) Per-dataset increment beyond entropy.
}
\label{fig:app_eta_incremental}
\end{figure*}

The main paper reports that, under native PPK retrieval, PPK entropy is the strongest single verification signal and pair $\eta$ alone falls behind.
Here we ask the complementary question: does $\eta$ still carry information \emph{beyond} each PPK confidence signal, rather than instead of it?
For each direction and dataset we fit a 5-fold stratified out-of-fold ridge-logistic probe on a baseline signal, and compare it with the same probe augmented by pair $\eta$, where $\eta$ is the implemented pair sensitivity evaluated for the candidate actually selected at top 1; datasets are macro-averaged within each seed and then averaged over three seeds, with seed-level robustness reported below as sign counts (Figure~\ref{fig:app_eta_incremental}).

Adding $\eta$ improves the score-based and margin-based probes consistently (I2T: $+0.023$ and $+0.041$ AUROC; T2I: $+0.024$ and $+0.037$), positive in 35 of 36 dataset/direction/seed conditions.
Beyond entropy, the increment is smaller and direction-dependent: clear for I2T ($+0.009$) but marginal for T2I ($+0.001$), positive in 12 of 18 conditions, with the largest I2T gain on WIT-EN ($+0.013$) and essentially none for T2I on COCO and WIT-EN.
This refines the main-paper conclusion: even when PPK retrieval already uses concentration, the scalar score and margin do not exhaust the pairwise information carried by $\eta$, whereas the full score distribution summarized by entropy does---almost entirely for T2I, and only partially for I2T.

\FloatBarrier
\subsection{Probabilistic Baselines}

We trained three probabilistic vision--language models under our protocol (CC3M, ViT-B/32, three seeds, the same evaluation pools and top-1 verification protocol) using their official code where possible.
ProLIP~\cite{chun2025prolip} is trained from scratch with its own recipe (sigmoid loss, tokenizer, augmentation), so its retrieval accuracy is not attributable to the probabilistic modeling alone.
PCME++~\cite{chun2024pcmepp}, designed to fine-tune a pre-trained CLIP, failed to train from scratch on CC3M, so we fine-tune each seed's OpenCLIP checkpoint with its official recipe; the same schedule with the CLIP loss leaves OpenCLIP unchanged (Table~\ref{tab:app_prob_baselines}), so its gain does not come from the extra training.
ProbVLM~\cite{Upadhyay_2023_ICCV} is a post-hoc adapter, so its retrieval equals OpenCLIP cosine; its official heads degenerate to near-chance uncertainty (also in its own COCO setting), so we report a stabilized variant with softplus heads.

\begin{table}[h]
\centering
\small
\setlength{\tabcolsep}{5pt}
\begin{tabular}{@{}llcccc@{}}
\toprule
& & \multicolumn{2}{c}{R@10} & \multicolumn{2}{c}{Verification AUROC} \\
\cmidrule(lr){3-4}\cmidrule(l){5-6}
Model & Signal & I2T & T2I & I2T & T2I \\
\midrule
OpenCLIP (cosine) & entropy & 0.320 & 0.277 & 0.704 & 0.733 \\
\quad + same fine-tuning, CLIP loss & -- & 0.320 & 0.278 & -- & -- \\
vMF-CLIP (PPK) & PPK entropy & 0.342 & 0.295 & 0.714 & 0.752 \\
\midrule
ProLIP (cosine) & query $\sigma$ & 0.361 & 0.319 & 0.558 & 0.427 \\
& pair $\sigma$ & & & 0.555 & 0.538 \\
& entropy & & & 0.712 & 0.754 \\
& margin / top-1 score & & & 0.579 / 0.585 & 0.653 / 0.599 \\
\midrule
PCME++ (CSD) & query $\sigma$ & 0.346 & 0.302 & 0.522 & 0.459 \\
& pair $\sigma$ & & & 0.528 & 0.478 \\
& margin / top-1 score & & & 0.597 / 0.588 & 0.648 / 0.587 \\
PCME++ (cosine) & pair $\sigma$ & 0.347 & 0.302 & 0.539 & 0.498 \\
\midrule
ProbVLM, stabilized & pair aleatoric & 0.320 & 0.277 & 0.617 & 0.654 \\
(on OpenCLIP) & query aleatoric & & & 0.519 & 0.655 \\
& pair epistemic & & & 0.566 & 0.609 \\
\bottomrule
\end{tabular}
\caption{
Probabilistic baselines under our protocol (three-dataset macro-average, three seeds).
Verification AUROC is computed on each model's own top-1 pairs; $\sigma$ scores are sign-flipped uncertainties.
}
\label{tab:app_prob_baselines}
\end{table}

ProLIP and PCME++ retrieve better than vMF-CLIP, but their learned uncertainties barely predict top-1 correctness (AUROC $0.43$--$0.56$; below chance for T2I except ProLIP's pair $\sigma$).
Score-distribution signals (ProLIP entropy, PCME++ margin) are stronger; vMF-CLIP's PPK entropy matches ProLIP's without added parameters or a separate uncertainty branch.

\paragraph{MC Dropout on vMF-CLIP.}
To compare estimators within one encoder, we also apply MC Dropout (50 passes, $p=0.2$, as for OpenCLIP in Table~\ref{tab:pair_verification}) to vMF-CLIP: AUROC $0.712\pm0.002$/$0.748\pm0.012$ under cosine retrieval and $0.729\pm0.003$/$0.749\pm0.008$ under PPK retrieval.
Single-pass PPK entropy ($0.714$/$0.752$) thus matches 50-pass MC Dropout at 1/51 of the cost, while pair $\eta$ under cosine retrieval approaches it for I2T ($0.697$) but not for T2I ($0.660$).

\FloatBarrier
\subsection{Calibration and Selective Prediction}

AUROC measures ranking, not calibration.
Table~\ref{tab:app_calibration} reports the native calibration of each retrieval rule (top-1 accuracy and mean top-1 probability; cosine at its logit scale, PPK at scale 1) and two selective-prediction metrics (AUPRC, AURC).

\begin{table}[h]
\centering
\small
\setlength{\tabcolsep}{4pt}
\begin{tabular}{@{}lccccccc@{}}
\toprule
& \multicolumn{3}{c}{Native calibration} & \multicolumn{2}{c}{AUPRC $\uparrow$} & \multicolumn{2}{c}{AURC $\downarrow$} \\
\cmidrule(lr){2-4}\cmidrule(lr){5-6}\cmidrule(l){7-8}
Block & accuracy & confidence & conf.\ $-$ acc. & entropy & pair $\eta$ & entropy & pair $\eta$ \\
\midrule
OpenCLIP, cosine & .103/.077 & .346/.429 & $+$.242/$+$.352 & .214/.203 & .138/.112 & .831/.860 & .871/.899 \\
vMF-CLIP, cosine & .089/.080 & .020/.041 & $-$.069/$-$.039 & .117/.123 & .170/.130 & .893/.893 & .863/.889 \\
vMF-CLIP, PPK & .113/.086 & .353/.411 & $+$.240/$+$.325 & \textbf{.256}/\textbf{.242} & .155/.120 & \textbf{.808}/\textbf{.842} & .856/.892 \\
\bottomrule
\end{tabular}
\caption{
Calibration (I2T/T2I, three-dataset macro-average, three seeds).
}
\label{tab:app_calibration}
\end{table}

\emph{Native calibration.} Table~\ref{tab:app_calibration} (left) and Figure~\ref{fig:app_dynamics}(b,c) show that OpenCLIP's cosine probabilities and vMF-CLIP's PPK probabilities are over-confident by a similar amount (I2T $+0.24$), so norm-driven sharpening does not amplify over-confidence; vMF-CLIP's cosine probabilities are instead under-confident, because its logit scale stays at initialization (Appendix~\ref{app:secF}).
\emph{Post-hoc calibration and selective prediction.} After Platt scaling (two-fold cross-fitting, also with folds split by image), every signal has ECE $\le0.02$.
As a selective predictor, PPK entropy achieves the highest AUPRC and the lowest AURC in both directions (Table~\ref{tab:app_calibration}, right).

\FloatBarrier
\subsection{Error Decomposition}

\begin{table}[h]
\centering
\small
\setlength{\tabcolsep}{6pt}
\begin{tabular}{@{}lllccc@{}}
\toprule
Encoder & Dir. & @$k$ & fixed by PPK & broken by PPK & net \\
\midrule
OpenCLIP & I2T & 1 & 219 & 225 & $-$6 \\
OpenCLIP & I2T & 10 & 351 & 455 & $-$104 \\
OpenCLIP & T2I & 1 & 502 & 504 & $-$2 \\
OpenCLIP & T2I & 10 & 832 & 830 & $+$2 \\
vMF-CLIP & I2T & 1 & 331 & 118 & $+$213 \\
vMF-CLIP & I2T & 10 & 555 & 197 & $+$358 \\
vMF-CLIP & T2I & 1 & 701 & 475 & $+$226 \\
vMF-CLIP & T2I & 10 & 1028 & 733 & $+$295 \\
\bottomrule
\end{tabular}
\caption{
Queries whose hit@$k$ changes when the same encoder switches from cosine to PPK retrieval (summed over the three datasets, mean over seeds).
}
\label{tab:app_error_decomp}
\end{table}

On frozen OpenCLIP features, PPK breaks about as many top-1 queries as it fixes, and more than it fixes at I2T R@10 (Table~\ref{tab:app_error_decomp}), i.e., it reshuffles rankings.
On vMF-CLIP, PPK fixes 2.8 times as many top-1 I2T queries as it breaks: the learned norms correct cosine errors systematically.

\end{document}